\documentclass[10pt,twocolumn,letterpaper]{article}
\usepackage[pagenumbers]{cvpr}
\usepackage{times}
\usepackage[T1]{fontenc}
\usepackage[utf8]{inputenc}
\usepackage{microtype}
\usepackage{amsmath,amssymb}
\usepackage{graphicx,booktabs,multirow}
\usepackage{enumitem,xspace,xcolor}
\usepackage{tikz}
\usetikzlibrary{arrows.meta,positioning,shapes.geometric,calc,decorations.pathreplacing}
\usepackage[most]{tcolorbox}

\definecolor{cvprblue}{rgb}{0.12,0.36,0.59}

\usepackage[pagebackref,breaklinks,colorlinks,allcolors=cvprblue]{hyperref}

\newcommand{\avsg}{\textup{\textsc{AVSG}}\xspace}
\newcommand{\muf}{micro-F$_1$\xspace}
\newcommand{\vv}{V2V\xspace}
\newcommand{\va}{V2A\xspace}
\renewcommand{\aa}{A2A\xspace}
\newcommand{\best}[1]{\textbf{#1}}

\definecolor{yesg}{RGB}{46,125,138}

\definecolor{refframe}{RGB}{72,94,124}
\definecolor{refback}{RGB}{248,250,253}
\newtcolorbox{refbox}[2][]{enhanced,colback=refback,colframe=refframe,
 boxrule=0.5pt,arc=1.5pt,left=4pt,right=4pt,top=4pt,bottom=4pt,boxsep=0pt,
 title={#2},fonttitle=\footnotesize\bfseries,coltitle=white,colbacktitle=refframe,
 toptitle=2pt,bottomtitle=2pt,before skip=8pt,after skip=8pt,#1}

\newcommand{\AVSGRepositoryURL}{https://github.com/Wang-Yuanqing/AVSG-Audio-Visual-Scene-Graphs-Measure-What-Omni-Modal-Models-Actually-Hear}
\title{Connecting Sight and Sound:\\ Benchmarking Audio-Visual Scene Graph Generation}
\author{Yuanqing Wang\quad Shijian Deng\quad Baris Coskunuzer\textsuperscript{*}\quad Yapeng Tian\textsuperscript{*}\\[3pt]
The University of Texas at Dallas\\[2pt]
{\small\href{mailto:yuanqing.wang@utdallas.edu}{\texttt{yuanqing.wang@utdallas.edu}}\qquad
\textsuperscript{*}Corresponding authors}}
\hypersetup{
  pdftitle={Connecting Sight and Sound: Benchmarking Audio-Visual Scene Graph Generation},
  pdfauthor={Yuanqing Wang, Shijian Deng, Baris Coskunuzer, Yapeng Tian},
  pdfsubject={Audio-visual scene graph generation},
  pdfkeywords={audio-visual scene graphs, multimodal understanding, video, audio, evaluation}
}

\begin{document}
\maketitle
\addtocontents{toc}{\protect\setcounter{tocdepth}{-1}}

\begin{abstract}
Videos contain not only entities and audible events,
but also relationships that give them meaning. A summary may
identify a musician, a guitar, and applause without saying
whether the guitar is audible or the audience is responding
to the performance. We introduce the Audio--Visual Scene Graph (\avsg) benchmark, which asks
omni-modal models to summarize a clip as an audio--visual
scene graph, with visible entities and sounds as nodes and
visual--visual, visual--audio, and audio--audio relations as
typed edges. Such graphs can be compared, queried, and scored
directly, with potential applications in relational retrieval
and structured summarization. \avsg\ contains 1{,}024 clips
from 455 source videos with human-corrected graphs, assesses
reference quality through a blinded edge audit, and scores
predictions deterministically without an LLM judge.
Across twelve model configurations, relation scores
consistently trail node recognition, and rankings shift
across relation families. Removing audio drops
Gemini-3.1-Pro's audio--audio F$_1$ from 0.762 to 0.459,
while LoRA fine-tuning raises Qwen2.5-Omni's overall
F$_1$ from 0.406 to 0.638 on held-out clips. Whether
fine-tuning increases the performance gain from audio for
audio--audio relations remains inconclusive.
\avsg\ makes audio--visual relational understanding a
measurable target, separating what models recognize from
how they connect sight and sound.
We release the annotations, saved predictions, and evaluation code on \href{\AVSGRepositoryURL}{GitHub}.
\end{abstract}

\vspace{-.2in}

\section{Introduction}
\label{sec:intro}

Large video collections are increasingly indexed, searched, and summarized for downstream use. Supporting these applications calls for representations that expose how a scene is organized: how people and objects interact, how visible activities connect to sound, and how audible events relate to one another. Making this relational structure explicit allows downstream systems to query particular interactions, compare their occurrence across clips, and inspect the relationships included in a summary. Audio--visual scene graphs offer a compact, interpretable, machine-readable representation that brings visible entities, sound events, and their relationships into a unified structure. These graphs complement natural-language descriptions and provide a systematic basis for relational retrieval, structured summarization, and direct evaluation of predicted entities and relations.

\begin{figure}[t]
\centering
\includegraphics[width=\linewidth]{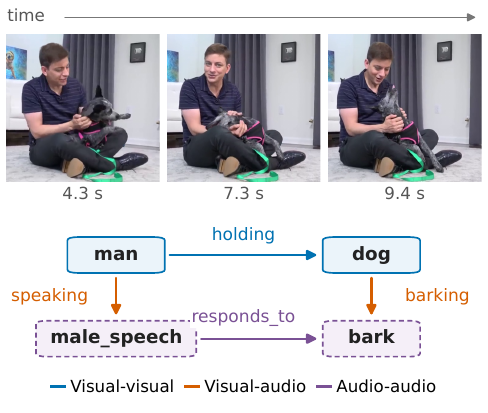}
\vspace{-7mm}
\caption{\textbf{Video frames and their complete clip-level \avsg\ annotation.} The graph represents visual and audio events and their relationships, including holding, speaking, barking, and speech responding to a bark. Relations are annotated using the full audio-visual clip. Unscored attributes are omitted.}
\label{fig:concept}
\vspace{-5mm}
\end{figure}

Scene graphs organize entities as nodes and their relationships as typed edges, a representation established for images and videos \citep{krishna2017visual,ji2020action,yang2023pvsg,rodin2024easg}. For audio--visual content, visible entities and audible events need to be distinguished: a visible object need not be sounding, and an audible event need not have a visible source. Explicit sound nodes allow visual interactions, visual--audio associations, and relationships among sounds to be represented within a unified graph (Fig.~\ref{fig:concept}). To construct these summaries automatically, we formulate the task as generating a scene graph directly from video and audio. We study general-purpose omni-modal models as candidate generators because they can receive both modalities and be prompted to express their predictions in a specified graph schema.

The ability to recognize scene content or answer questions about it does not, by itself, establish that a model can assemble an accurate graph of the scene. Graph generation requires jointly selecting salient visible entities and audible events and recovering the connections among them. We therefore ask: \emph{how reliably can general-purpose omni-modal models generate structured audio--visual scene graphs?} Existing audio--visual benchmarks assess related capabilities, including event correspondence, sounding objects, conversation, and multimodal question answering \citep{tian2018ave,zhou2022avs,avqa,jia2024avconv,li2025omnibench}. Prior graph-based systems use visual structure for audio source separation or generate auditory relations for downstream supervision \citep{chatterjee2021avsgs,lv2025shrike}. These approaches address complementary tasks, but do not directly evaluate the joint generation of visible entities, sound events, and their relations.

To investigate this question, we introduce \avsg, a benchmark of 1,024 human-corrected clips
from 455 source videos. Its graphs represent visible entities
and sounds using a closed vocabulary of 110 node classes,
together with 53 typed relations spanning visual--visual
(\vv), visual--audio (\va), and audio--audio (\aa) interactions.
A deterministic class-constrained alignment supports
reproducible precision, recall, and F$_1$ evaluation without
an LLM judge. The task measures class-typed relational
structure rather than fully grounded scene reconstruction:
the metric does not distinguish same-class instances, and
\aa\ relations summarize dialogue and reactions at clip level
without temporal localization.

Benchmark quality is essential when generated graphs are
evaluated against a human reference. We document the
model-assisted screening and human correction process,
quantify differences between the Gemini-3.1-Pro prefills
and the final references, and conduct independent quality
checks. A blinded audit by volunteers who neither created
the annotations nor saw the prefills unanimously supports
106 of 114 sampled gold edges, with a design-weighted support
rate of 91.0\%. We also examine valid model predictions that
remain unmatched by the reference, identifying limitations
of single-reference evaluation.

Evaluation across twelve model configurations reveals three
findings. First, relation prediction remains substantially
harder than node recognition: edge F$_1$ is lower than node
F$_1$ for every configuration, and the best \vv\ F$_1$
is about 0.5. Rankings also differ across relation families:
Qwen2.5-Omni ranks fourth among the nine open configurations
on node F$_1$ but first on \aa\ F$_1$. Second, models obtain
different performance gains from audio for relation prediction.
Gemini-3.1-Pro achieves 0.692 overall F$_1$, compared with
0.608 for the strongest open configuration, Qwen3-Omni-Thinking.
Removing audio reduces Gemini's dialogue F$_1$ by 0.331,
and its \aa\ advantage persists on relations absent from
the original annotation prefills. Third, LoRA fine-tuning
substantially improves graph generation, raising
Qwen2.5-Omni's overall F$_1$ from 0.406 to
0.638 on source-disjoint held-out clips, approaching
Gemini-3.1-Pro's 0.672 on the same clips. However, changes
in the performance gain from audio depend on the evaluated
component. The gain increases for audio-class recall, while
an increase for \aa\ is not established. These results
demonstrate the value of evaluating graph accuracy and
the performance gain from audio separately.

Our contributions are threefold:

(1) \avsg, a human-reviewed benchmark for generating
interpretable audio--visual scene graphs with explicit
visual and sound nodes and three relation families, together
with deterministic graph scoring;

(2) A comprehensive assessment of benchmark quality and evaluation reliability through annotation provenance, independent validation, and analysis of valid predictions unmatched by the reference; 

(3) 
A systematic evaluation of twelve model configurations, including audio-removal and fine-tuning experiments that reveal challenges in relational prediction and distinguish graph accuracy from gains attributable to audio.

\section{Related Work}
\label{sec:related}

\textbf{Scene graphs for images and video.}
Visual Genome~\cite{krishna2017visual} supports structured prediction of objects and their relations, with subsequent work developing contextual graph models~\cite{xu2017scenegraph,zellers2018neural}.
Scene graphs also serve as structured queries: Johnson et al.~\cite{johnson2015retrieval} retrieve images by matching graphs rather than keywords.
VidVRD~\cite{shang2017vidvrd}, Action Genome~\cite{ji2020action}, PVSG~\cite{yang2023pvsg}, and EASG~\cite{rodin2024easg} extend relational representations to video, including tracked, panoptic, or egocentric entities.
\avsg\ focuses on compact clip-level graphs containing
both visual entities and explicit sound nodes, with
visual--visual, visual--audio, and audio--audio relations.

\smallskip

\noindent \textbf{Graphs in audio--visual understanding.}
Audio and graphs have already been combined in several settings (Table~\ref{tab:compare}).
AVSGS~\cite{chatterjee2021avsgs} partitions visual object graphs into subgraphs that condition audio source separation; AESGG~\cite{yu2026aesgg} uses auditory features to improve visual object and relation prediction.
AV-ConvGraph~\cite{jia2024avconv} predicts speaking and listening relations between person nodes.
MM-OR~\cite{ozsoy2025mmor} uses audio and other sensor streams to generate graphs of surgical staff, tools, and their interactions, evaluated by predicate macro-F$_1$.
SHRIKE~\cite{lv2025shrike} generates segment-level object triplets, including relative loudness between instruments, as supervision for audio--visual question answering.
Across these works, audio conditions or informs graphs of
visual entities, or appears as relations between them.
\avsg\ instead represents sounds as explicit nodes alongside
visible entities, with typed visual--audio associations
and audio--audio interactions. It directly evaluates the
resulting joint graphs against human-corrected references.

\begin{table}[t]
\centering
\footnotesize
\setlength{\tabcolsep}{3pt}
\renewcommand{\arraystretch}{1.05}
\caption{Graph content and evaluation targets of related audio--visual tasks. \avsg\ explicitly represents sound nodes and scores the joint graph across three relation families.}
\label{tab:compare}
\begin{tabular}{@{}lp{0.60\columnwidth}@{}}
\toprule
\textbf{Resource/method} & \textbf{Graph content; evaluation target} \\
\midrule
AVSGS~\cite{chatterjee2021avsgs} & Visual object subgraphs; source separation \\
AV-ConvGraph~\cite{jia2024avconv} & Person speaking/listening links; relation prediction \\
MM-OR~\cite{ozsoy2025mmor} & Staff/tool action and spat. links; predicate F$_1$ \\
SHRIKE~\cite{lv2025shrike} & Spatial/action/auditory triplets; QA accuracy \\
AESGG~\cite{yu2026aesgg} &
Audio-enhanced visual entities and relations; scene-graph prediction \\
\textbf{\avsg} & Visual/sound nodes, \vv/\va/\aa; node/edge F$_1$ \\
\bottomrule
\end{tabular}

\vspace{-.2in}
\end{table}

\smallskip

\noindent \textbf{Audio--visual evaluation.}
Existing benchmarks address audio--visual event recognition
\cite{gemmeke2017audioset,chen2020vggsound},
localization~\cite{tian2018ave,geng2023unav},
parsing~\cite{tian2020avvp}, segmentation~\cite{zhou2022avs},
dialogue~\cite{alamri2019avsd}, and question answering
\cite{avqa,yang2022avqa,yun2021panoavqa}.
LongVALE~\cite{longvale}, our video source, provides
time-aware audio--visual event annotations.
OmniBench, AV-Odyssey, and WorldSense evaluate broad
multimodal reasoning capabilities
\cite{li2025omnibench,gong2024avodyssey,hong2026worldsense},
while AVHBench and AVUT include open-ended captioning and speaker--person matching
\cite{sungbin2025avhbench,yang2025avut}.
AVTrustBench~\cite{chowdhury2025avtrustbench} and
Kim and Seo~\cite{kim2026listen} investigate modality
dependence and visual shortcuts.
Recent benchmarks examine more structured audio--visual
relationships. FAVE evaluates temporal alignment and event
relationships, JointAVBench tests reasoning that requires joint
audio--visual evidence, and AVSCapBench measures visual, audio,
and cross-modal information in captions
\cite{lu2026fave,chao2026jointavbench,wang2026avscap}.
These benchmarks probe relationships through targeted questions,
predictions, or descriptions. \avsg\ addresses a complementary
task: \emph{generating a unified relational representation of an
entire clip}, in which each entity, sound, and relation is an
explicit, separately scored prediction, and audio-removal tests
show how each component depends on what the model hears.

\smallskip

\noindent \textbf{Generative graph evaluation.}
Large models supply triplet supervision for weakly supervised scene-graph generation~\cite{kim2024llm4sgg}, generate open-ended image scene graphs~\cite{wang2024asmv2}, predict dynamic scene graphs~\cite{cui2025lmmdsgg}, and generate scene graphs from text~\cite{yang2025tsgbench}.
SPICE~\cite{anderson2016spice} evaluates captions by parsing them into scene graphs, and Smatch~\cite{cai2013smatch} scores graphs by optimal alignment.
\avsg\ removes the parsing step: models emit
graphs directly, and predictions are aligned to a human-reviewed
reference under a fixed vocabulary, without an LLM judge.

\section{The \avsg Benchmark}
\label{sec:dataset}

\subsection{Task and Representation}
\label{sec:task}

We formulate audio--visual scene graph generation as a structured video summarization task in which a model explicitly represents the salient visible entities, audible events, and relationships in a clip.

Given a video clip and its audio, a model generates a graph
$G=(N,E)$ of salient visible entities, sounds, and their
relations (Figure~\ref{fig:concept}). Each node has a
modality $\mu\in\{\mathrm{v},\mathrm{a}\}$, a class $c$,
and a descriptive attribute. The vocabulary contains
74 visual classes, 36 audio classes, and 53 modality-typed
relations (Appendix~\ref{app:vocab}). The rubric specifies
substitutions, such as banjo$\rightarrow$\texttt{guitar}
with attribute \emph{banjo}, and limits annotations to
2--10 nodes, targeting 4--6.

Three relation families capture complementary information.
\vv\ describes actions and spatial relationships between visible
entities, such as a person \texttt{playing} a \texttt{guitar}.
\va\ connects visible entities to the sounds they produce, such as
the same person \texttt{playing} a \texttt{guitar\_sound};
this distinguishes a visible guitar from an audible performance.
\aa\ captures relationships among sounds, including
dialogue and reactions, through \texttt{in\_dialogue\_with}
and \texttt{responds\_to}. Background sounds remain
isolated, while audible sources outside the visual
annotation can appear as audio nodes without source edges.
Relations summarize the clip rather than annotate precise
temporal boundaries.

\subsection{Curation and Reference Quality}
\label{sec:curation}

\begin{figure*}[t]
\centering
\includegraphics[width=\textwidth]{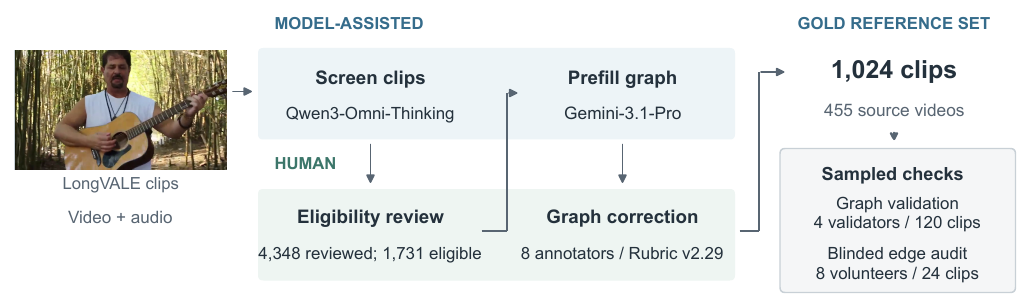}
\vspace{-7mm}
\caption{Dataset construction and annotation workflow. Qwen3-Omni-Thinking screening is followed by human eligibility review, Gemini-3.1-Pro prefills, and human correction under rubric v2.29. Independent quality checks assess sampled graphs and relations. The annotation and blinded-audit interfaces appear in Appendix~\ref{app:interfaces}.}
\label{fig:workflow}
\vspace{-.2in}
\end{figure*}

\noindent \textbf{Collection.} \quad
Clips inherit LongVALE's event boundaries~\citep{longvale}. Of 88{,}191 metadata records, the processed source batches contain 32{,}490 clips. Qwen3-Omni-Thinking~\citep{qwen3omni} screened for a visible sound source plus another audible event: 4{,}260 clips were marked KEEP, 22{,}104 REJECT, and 6{,}126 had no recorded decision. Humans reviewed all KEEP clips and 88 without decisions, accepting 1{,}731 of 4{,}348 and rejecting 2{,}617. They rejected 2{,}530 model KEEPs (59.4\%). A subsequent screening pass covered 309 queued clips; humans accepted 50 model rejects, 22 of which were released. Annotation stopped at 1{,}024 completed clips within the available time, leaving 707 eligible clips unfinished. This defines an audio-salient LongVALE subset, not a random sample of web video (Appendix~\ref{app:pipeline}).

\smallskip 

\noindent \textbf{Human correction.} \quad
\label{sec:annotation}
Eight trained annotators corrected Gemini-3.1-Pro prefills against rubric v2.29 using the interface in Appendix~\ref{app:interfaces}. Comparing the original annotation batches with gold under full-graph alignment, 958/1{,}023 graphs differ (93.65\%) and 1{,}655/4{,}429 gold edges are absent from the prefills (37.37\%); one saved prefill is empty. These changes include vocabulary revisions. All gold graphs satisfy vocabulary, node-budget, and background-isolation checks. On the 186 prefill-absent \aa\ edges, Gemini-3.1-Pro recovers 53.2\%, versus 16.7\% for the strongest open model on this subset (Qwen2.5-Omni). Its lead thus extends beyond prefilled relations (Appendix~\ref{app:editstats}).

\smallskip 

\noindent \textbf{Independent validation.} \quad
\label{sec:validation}
Four validators who had neither annotated gold nor seen prefills accepted 224/236 shown-graph judgments (94.9\%) over 120 sampled clips. This measures graph-level acceptability. We additionally audited individual relations with eight non-author student volunteers from the same university, without research collaboration with the authors. None had annotated gold or seen prefills. We randomly sampled 12 clips from each of the \aa-present and \aa-absent strata (395 and 629 clips), yielding 114 gold edges and 21 unmatched model edges. Volunteers independently provided 330 judgments on these 135 edges, with 2--3 raters per edge. Provenance and others' answers were hidden; no answer was preselected or target acceptance rate supplied. Correct requires media-supported endpoints, relation, direction, and compliance with the displayed rubric rule.

\begin{table}[t]
\centering
\caption{Blinded edge audit. Acceptance requires all available raters to select Correct; Incorrect and Cannot tell both count as non-acceptance. Counts describe the sampled edges.}
\label{tab:edgeaudit}
\small
\begin{tabular}{lrr}
\toprule
Gold family & Audited & Unanimously correct \\
\midrule
\vv & 56 & 52 \\
\va & 46 & 42 \\
\aa & 12 & 12 \\
\midrule
Total & 114 & 106 \\
\bottomrule
\end{tabular}
\vspace{-.2in}
\end{table}

We retain all judgments and require unanimity (Table~\ref{tab:edgeaudit}). Weighting edges by inverse clip inclusion probability gives 91.0\% acceptance. Among sampled unmatched predictions, 6/10 Gemini-3.1-Pro and 5/11 Qwen3-Omni-Thinking edges also receive unanimous support. These valid alternatives show that single-reference matching under-credits some correct predictions (Appendix~\ref{app:edgeaudit}).

\smallskip 

\begin{figure*}[t]
\centering
\includegraphics[width=\textwidth]{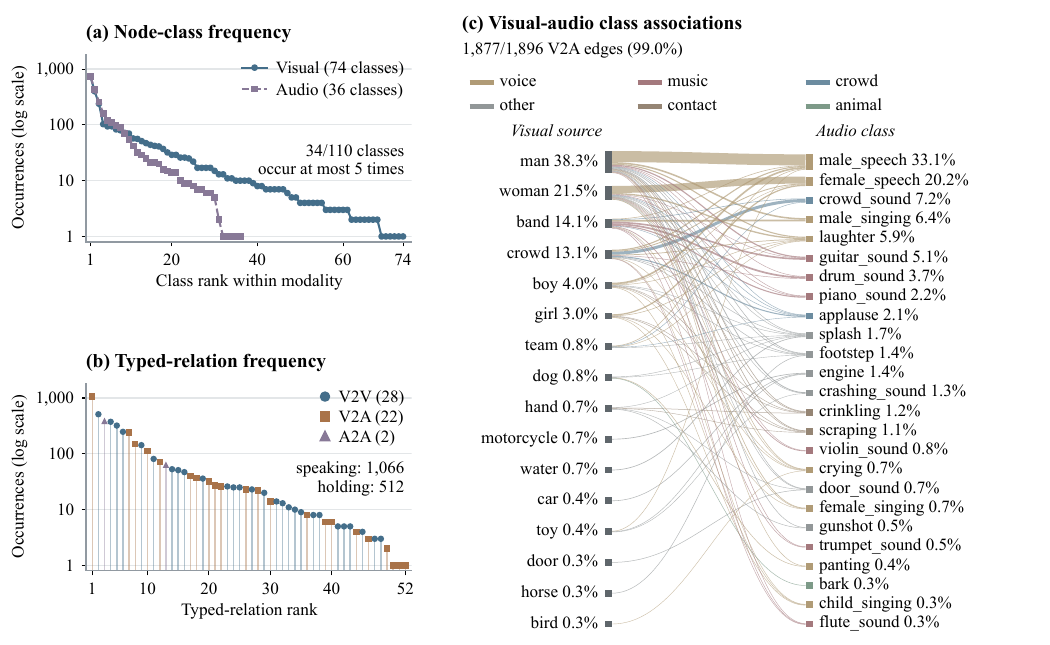}
\vspace{-7mm}
\caption{AVSG exhibits long-tailed class and relation frequencies and varied source--sound associations. (a) All 110 node classes, ranked within modality. (b) All 52 observed modality-typed relations, ranked across families. (c) Class-typed \va\ links between classes with at least five incident \va\ edges in the full corpus, covering 1,877/1,896 edges (99.0\%). Line width encodes edge count; labels give each class's share of all \va\ edges.}
\label{fig:statistics}
\vspace{-.2in}
\end{figure*}

\noindent \textbf{Corpus.} \quad
\label{sec:stats}
The 1{,}024 clips come from 455 source videos and contain 5{,}297 nodes and 4{,}433 edges over 7.96 hours (median clip: 14.0\,s). Audio accounts for 46\% of nodes; 53\% of edges involve audio. All 110 node classes and 52 of 53 typed relations occur, but 34 classes appear at most five times (Figure~\ref{fig:statistics}). The 1{,}896 \va\ edges span 102 source--sound class pairs: a single source class can connect to multiple sound classes. Sound attribution is not trivial: 602 audio nodes (24.6\%) have no annotated visual-source link, 480 of them fully isolated. Duplicate-class nodes occur in 331 clips (32.3\%), motivating class-constrained alignment. Appendix~\ref{app:pipeline} gives additional composition and frequency statistics.

\subsection{Deterministic Class-Typed Scoring}
\label{sec:metric}

For well-formed graphs, let $G=(N,E)$ and $\hat G=(\hat N,\hat E)$ denote the reference and prediction. Following semantic overlap scoring in SPICE~\citep{anderson2016spice}, we count typed node classes as a multiset. Writing $n_G(\mu,c)$ for a typed class count,
\begin{equation}
T_N=\sum_{\mu,c}\min\{n_G(\mu,c),n_{\hat G}(\mu,c)\}.
\label{eq:mainnodes}
\end{equation}
Attributes and arbitrary identifiers are not compared. For edges, let $\mathcal M$ contain all partial injective maps $m:\hat N\rightharpoonup N$ preserving both class and modality. An edge's canonical key is
\begin{equation}
k(r,u,v)=\begin{cases}
(r,\{u,v\}),&r\in\mathcal S,\\
(r,u,v),&r\notin\mathcal S,
\end{cases}
\label{eq:maincanonical}
\end{equation}
where $\mathcal S=\{\texttt{next\_to},\texttt{playing\_with},\allowbreak\texttt{in\_dialogue\_with}\}$. Using Eq.~\ref{eq:maincanonical}, let $c_G(k)$ count reference edges with key $k$, and $c_{\hat G,m}(k)$ count mapped prediction edges whose endpoints both have images under $m$. The Smatch-style objective~\citep{cai2013smatch} is
\begin{equation}
\begin{split}
m^*&\in\arg\max_{m\in\mathcal M}\sum_k\min\{c_G(k),c_{\hat G,m}(k)\},\\
T_E&=\sum_k\min\{c_G(k),c_{\hat G,m^*}(k)\}.
\end{split}
\label{eq:mainalignment}
\end{equation}
Eq.~\ref{eq:mainalignment} consumes each reference edge at most once. The implementation enumerates maximal injections within each typed class, with deterministic tie-breaking. Family counts use the \emph{same} total-edge alignment, not separate family optima. A 200{,}000-combination cap invokes a deterministic fallback on four prediction records; separate upper-bound checks certify optimal edge counts in these cases. Appendix~\ref{app:metricformal} documents these checks and malformed-output handling.
For component $q$, counts pool across clips before computing
\begin{equation}
F_{1,q}^{\mathrm{micro}}=
\frac{2\sum_i T_{i,q}}{\sum_i(P_{i,q}+G_{i,q})},
\label{eq:mainmicro}
\end{equation}
where $P_{i,q}$ and $G_{i,q}$ are predicted and reference item counts. Eq.~\ref{eq:mainmicro} scores nodes, each relation family, all edges, and \textbf{ALL}, for which $T_{i,q}=T_N+T_E$ and item counts include both nodes and edges. Empty pooled denominators score zero. Macro-F$_1$ additionally excludes clips empty in both prediction and reference.

\smallskip 

\noindent \textbf{Interpretation.} \quad
Exact total-edge matching is invariant to node numbering. Family counts can differ across tied optima; Appendix~\ref{app:tie_sensitivity} tests the archived ID-order tie rule. When gold has a single person with two outgoing actions, splitting them across two predicted people cannot match both. However, a same-class speaker--speech swap can score perfectly. \va\ therefore measures class-level source--sound attribution, sufficient for queries such as ``a person playing an audible guitar,'' rather than verified instance identity. Single-reference F$_1$ measures agreement with a curated graph; the unmatched-edge audit establishes that some valid relations receive no credit. Content-free baselines (Appendix~\ref{app:fulltables}) calibrate this agreement. Empty and random graphs attain ALL 0.000 and 0.024. Corpus-informed one- and two-speaker templates attain ALL 0.260 and 0.326. The latter scores 0.196 \aa\ F$_1$ without clip input, close to the best untuned open model's 0.201 (Table~\ref{tab:main}). Further scope and limitations appear in Appendix~\ref{app:scope}.

\section{Benchmarking Graph Generation}
\label{sec:experiments}

\subsection{Evaluation Protocol}
\label{sec:setup}
We evaluate twelve configurations: three Gemini models~\citep{gemini25,gemini31pro,gemini35flash}, thinking and instruct variants of Qwen3-Omni and Nemotron~\citep{qwen3omni,nemotronomni}, and five 7--9B open models~\citep{qwen25omni,minicpmo,videosalmonn2,interactiveomni,omnivinci}. All receive video and audio through their native input paths. The \emph{raw} condition supplies no caption; the \emph{caption} condition additionally provides the LongVALE source caption. Our main comparison uses raw inputs. All configurations use a fixed rubric prompt with three worked examples; model-specific role templates and decoding settings follow their runners (Appendix~\ref{app:repro}). These are untuned prompted models, distinct from the fine-tuned models in \S\ref{sec:ft}.

A shared parser repairs JSON syntax while preserving out-of-vocabulary (OOV) predictions. Decode-level recovery changes sampling settings, not the task prompt. Across 24 model--setting combinations, 24{,}568/24{,}576 records parse (99.97\%); the eight remaining failures score as empty predictions. Every evaluation covers all 1{,}024 clips. Appendix~\ref{app:heal} records recovery and failure handling.

We report 95\% percentile intervals from 10{,}000 bootstrap samples of the 455 source videos, keeping each video's clips together. Comparisons use shared resamples, so their intervals are paired. Intervals reflect source-sampling uncertainty for the fixed outputs, rather than repeated decoding or annotation uncertainty. Appendix Tables~\ref{tab:fullci_raw}--\ref{tab:fullci_caption} provide every metric for all 24 rows.

Vocabulary and frame-budget controls are detailed in Appendices~\ref{app:oov} and~\ref{app:repro}. OOV-only relabeling at fixed graph structure bounds Qwen3-Omni-Thinking at 0.639 ALL versus Gemini-3.1-Pro's 0.692, while doubling its frame cap yields no resolved gain. Rankings apply to the evaluated input and API protocols.

\subsection{Accuracy and Relation Structure}
\label{sec:results}
\smallskip 

\noindent \textbf{Relations remain harder than nodes.} 
In Table~\ref{tab:main}, the Gemini models cluster at 0.685--0.692 ALL, and Qwen3-Omni-Thinking is the strongest open configuration at 0.608. The paired Gemini-3.1--Qwen3 gap is $+0.084$ $[0.067,0.101]$. Their node scores differ by 0.066, compared with 0.116 for pooled edges. Even Gemini's best \vv\ score is only 0.504, despite node F$_1$ near 0.78. The structured output exposes relation errors that entity recognition alone would conceal; Figure~\ref{fig:qualitative_prediction} illustrates one such prediction.

\smallskip 

\noindent \textbf{Thinking configurations improve graph accuracy.}
Qwen3's thinking variant exceeds its instruct variant by 0.117 ALL; the corresponding Nemotron difference is 0.154. Gains span both node and edge prediction. These are comparisons of complete checkpoints and inference configurations, not an isolated causal effect of reasoning tokens. They motivate testing whether better graph output is accompanied by larger audio-removal gaps (\S\ref{sec:analysis}).

\smallskip 

\noindent \textbf{Dialogue and reaction have different difficulty.}
The 453 gold \aa\ edges contain 389 dialogue and 64 reaction relations, so pooled \aa\ is dominated by dialogue. Gemini-3.1 achieves 0.813 dialogue F$_1$ but 0.396 reaction F$_1$ (Table~\ref{tab:a2amain}). Qwen2.5 has the highest pooled open-model \aa\ score (0.201), yet its reaction F$_1$ is 0.025. Reporting both relation types prevents a strong dialogue score from being read as broad temporal interaction understanding. The benchmark captures clip-level relational structure, without requiring event timestamps or identifying which individual spoke.

\begin{table}[ht]
\centering
\caption{Relation-specific accuracy under the same full-graph alignment. False positives on clips without the relation remain in the denominator. All models appear in Table~\ref{tab:a2atype}.}
\label{tab:a2amain}
\small
\setlength{\tabcolsep}{4pt}
\begin{tabular}{lrl}
\toprule
Gemini-3.1 relation & Gold & F$_1$ [95\% CI] \\
\midrule
\texttt{in\_dialogue\_with} & 389 & 0.813 [0.777,0.846] \\
\texttt{responds\_to} & 64 & 0.396 [0.252,0.525] \\
\bottomrule
\end{tabular}
\end{table}

\begin{table*}[t]
\centering
\caption{Raw graph generation on all 1{,}024 clips, with source-video bootstrap intervals. Edge pools the three relation families; ALL pools nodes and edges. Bold marks the highest displayed score; underlines mark the highest open-model score. The corpus-informed template receives no clip input. Size gives total/active parameters for MoE models; Nemotron-Omni abbreviates Nemotron-3-Nano-Omni. Serving protocols appear in Appendix~\ref{app:repro}.}
\label{tab:main}
\normalsize
\renewcommand{\arraystretch}{1.12}
\setlength{\tabcolsep}{3pt}
\begin{tabular*}{\textwidth}{@{\extracolsep{\fill}}llrrrrrrl@{}}
\toprule
Model & Size & Node & \vv & \va & \aa & Edge & \textbf{ALL} & ALL 95\% CI \\
\midrule
Gemini-2.5-Pro & -- & 0.777 & \best{0.504} & 0.662 & 0.668 & \best{0.590} & \best{0.692} & [0.669,0.714] \\
Gemini-3.1-Pro & -- & \best{0.781} & 0.494 & \best{0.663} & \best{0.762} & 0.587 & \best{0.692} & [0.669,0.715] \\
Gemini-3.5-Flash & -- & 0.775 & 0.490 & 0.634 & 0.702 & 0.573 & 0.685 & [0.661,0.708] \\
\midrule
Qwen3-Omni (think) & 30B/3B & \underline{0.715} & \underline{0.378} & \underline{0.602} & 0.172 & \underline{0.471} & \underline{0.608} & [0.584,0.631] \\
Qwen3-Omni (instruct) & 30B/3B & 0.635 & 0.222 & 0.459 & 0.012 & 0.320 & 0.491 & [0.458,0.524] \\
Nemotron-Omni (think) & 30B/3B & 0.662 & 0.348 & 0.520 & 0.141 & 0.411 & 0.550 & [0.527,0.574] \\
Nemotron-Omni (instruct) & 30B/3B & 0.501 & 0.184 & 0.328 & 0.104 & 0.246 & 0.396 & [0.369,0.425] \\
Qwen2.5-Omni & 7B & 0.568 & 0.146 & 0.370 & \underline{0.201} & 0.248 & 0.418 & [0.397,0.439] \\
MiniCPM-o-4.5 & 9B & 0.318 & 0.115 & 0.305 & 0.024 & 0.175 & 0.265 & [0.237,0.296] \\
InteractiveOmni & 8B & 0.417 & 0.068 & 0.181 & 0.062 & 0.118 & 0.280 & [0.261,0.302] \\
video-SALMONN~2+ & 7B & 0.371 & 0.102 & 0.129 & 0.126 & 0.106 & 0.254 & [0.233,0.277] \\
OmniVinci & 9B & 0.381 & 0.032 & 0.124 & 0.008 & 0.078 & 0.250 & [0.233,0.268] \\
\midrule
Two-speaker template & -- & 0.400 & 0.000 & 0.351 & 0.196 & 0.223 & 0.326 & -- \\
\bottomrule
\end{tabular*}
\vspace{-5pt}
\end{table*}

\section{When Does Audio Improve Graph Summaries?}
\label{sec:analysis}

An accurate audio--visual graph is not necessarily one
that benefits from acoustic evidence. For example, a model
may infer a conversation from two visible people or predict
instrument sounds from a performance scene, even without
hearing the clip. Such predictions may agree with the
reference, but their accuracy alone does not reveal the
contribution of audio. This distinction matters when
generated graphs are used as structured summaries of
what a video actually contains.

We therefore examine two complementary questions:
\emph{How does removing audio affect graph generation?}
And \emph{when fine-tuning improves graph accuracy, does
it also increase the performance gain from audio?}

\subsection{What Changes When Audio Is Removed?}
\label{sec:hearing}
\label{sec:hear}

We evaluate the contribution of audio through a controlled
input intervention. All nine open configurations and
Gemini-3.1-Pro are rerun on the same 1{,}024 clips without
audio. Open models receive video-only inputs; Gemini
receives video-only remuxes through the same API.
The task prompt is unchanged, and serving details appear
in Appendix~\ref{app:repro}. Both conditions are evaluated against the same
audio--visual reference graphs.

For model $f$ and metric $q$, let
$S_q(f;\mathrm{AV})$ and $S_q(f;\mathrm{V})$
denote scores with and without audio. We define
the performance gain from audio as
$\Delta_q(f)=
S_q(f;\mathrm{AV})-S_q(f;\mathrm{V}).$
We report this difference for graph F$_1$ and audio-class
recall. The latter measures recovery of gold audio-node
classes, independently of predicted visual nodes:
\begin{equation}
R_{\mathrm{audio}}=
\frac{\sum_i\sum_c\min\{n_{G_i}(\mathrm{a},c),
n_{\hat G_i}(\mathrm{a},c)\}}
{\sum_i\sum_c n_{G_i}(\mathrm{a},c)}.
\label{eq:audiorecall}
\end{equation}
A positive $\Delta_q$ indicates higher accuracy when
audio is available. This is an observed performance
difference, not a measure of the fraction
of individual relations grounded in sound: removing
audio may change graph content and node alignment,
while visual cues and learned priors can still support
correct predictions.

\smallskip 

\begin{figure*}[t]
\centering
\includegraphics[width=.85\textwidth]{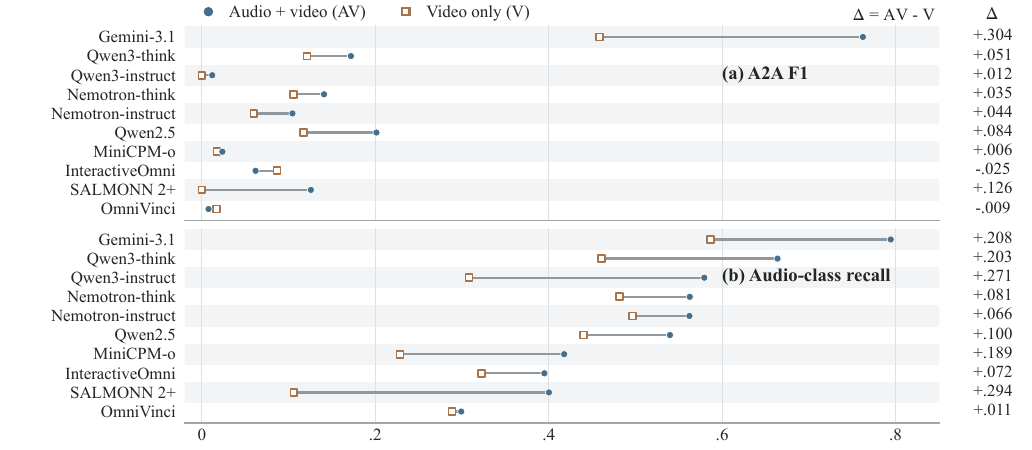}
\vspace{-3mm}
\caption{Audio removal reveals how graph accuracy changes when acoustic input is withheld. Connected points compare audio+video (AV) and video-only (V) scores on all 1{,}024 clips; $\Delta=\mathrm{AV}-\mathrm{V}$. (a) \aa\ F$_1$. (b) Audio-class recall. Absolute scores: Table~\ref{tab:noaudio}.}
\label{fig:audio_ablation}
\label{fig:deafness}
\vspace{-3mm}
\end{figure*}

\begingroup\clubpenalty=10000
\noindent \textbf{Audio improves Gemini's \aa\ accuracy.}
Figure~\ref{fig:audio_ablation}a shows that
Gemini-3.1-Pro's \aa\ F$_1$ drops from 0.762 with audio
to 0.459 without it, giving $\Delta_{\mathrm{A2A}}=+0.304$
$[0.254,0.356]$; the dialogue-specific gap is
$+0.331$ $[0.279,0.387]$. Acoustic input thus makes a
substantial contribution to recovering these relations,
while the video-only score of 0.459 shows that considerable
reference agreement is possible without hearing the clip.
Open models show far smaller \aa\ gaps: Qwen3-Omni-Thinking's
is $+0.051$ $[-0.003,0.103]$. video-SALMONN~2+ has the largest
open gap, $+0.126$ $[0.096,0.156]$, but reaches only 0.126
\aa\ F$_1$ with audio, so a large gap does not imply
accurate relational extraction.
\par\endgroup

\smallskip 

\noindent \textbf{Hearing sounds is not relating them.}
Audio-class recall (Eq.~\ref{eq:audiorecall}) orders
models differently (Figure~\ref{fig:audio_ablation}b).
Qwen3-Omni-Instruct's recall gap is $+0.271$ $[0.244,0.298]$,
larger than Gemini-3.1-Pro's $+0.208$ $[0.183,0.234]$, while its
\aa\ F$_1$ with audio is only 0.012.
video-SALMONN~2+ shows the largest recall gap,
$+0.294$ $[0.267,0.322]$. Pooled scores can also hide such
effects: Qwen2.5-Omni's ALL gap is only $+0.008$
$[-0.005,0.022]$, despite an \aa\ gap of $+0.084$
$[0.042,0.127]$. Aggregate graph accuracy therefore
cannot substitute for component-level audio-removal
analysis.

\subsection{Does Fine-Tuning Increase the Performance Gain from Audio?}
\label{sec:reasoning}
\label{sec:finetuning}
\label{sec:ft}

We next investigate whether learning to generate more
accurate graphs also increases the performance gain
from audio. We fine-tune Qwen2.5-Omni and
Qwen3-Omni-Instruct using LoRA on a source-disjoint
split of 827 training clips from 364 videos and
197 test clips from 91 videos. Both models are
trained for two epochs with fixed settings and no
hyperparameter search (Appendix~\ref{app:ft}).

\begin{table}[ht]
\centering
\caption{Held-out graph generation on 197 clips. AV uses video and audio; V removes audio. All rows use the same test set, distinct from the full-corpus results in Table~\ref{tab:main}. The two bottom rows are untuned references.}
\label{tab:lora}
\footnotesize
\setlength{\tabcolsep}{4pt}
\begin{tabular}{lrrrr}
\toprule
& \multicolumn{2}{c}{ALL} & \multicolumn{2}{c}{\aa} \\
\cmidrule(lr){2-3}\cmidrule(lr){4-5}
Model & AV & V & AV & V \\
\midrule
Qwen2.5-Omni & 0.406 & 0.394 & 0.222 & 0.119 \\
\quad + LoRA & 0.638 & 0.585 & 0.597 & 0.497 \\
Qwen3-Omni (instruct) & 0.447 & 0.380 & 0.000 & 0.000 \\
\quad + LoRA & 0.644 & 0.595 & 0.539 & 0.486 \\
\midrule
Qwen3-Omni (think) & 0.591 & -- & 0.140 & -- \\
Gemini-3.1-Pro & 0.672 & 0.636 & 0.715 & 0.504 \\
\bottomrule
\end{tabular}
\vspace{-2.4pt}
\end{table}

\smallskip 

\begingroup
\clubpenalties 2 10000 0\relax
\noindent \textbf{Graph accuracy improves strongly,
including without audio.} 
LoRA raises held-out ALL F$_1$ from 0.406 to 0.638 for
Qwen2.5-Omni and from 0.447 to 0.644 for Qwen3-Omni-Instruct
(Table~\ref{tab:lora}). Both exceed untuned Qwen3-Omni-Thinking
and approach Gemini-3.1-Pro's 0.672 on the same clips.
Video-only ALL also increases, from 0.394 to 0.585 and
0.380 to 0.595, respectively. Qwen2.5-Omni's \aa\ gains are
nearly identical with (+0.375) and without (+0.378) audio.
We therefore measure the change in the performance gain
from audio after fine-tuning as
\begin{equation}
\Gamma_q=
\Delta_q(f_{\mathrm{tuned}})
-
\Delta_q(f_{\mathrm{base}}).
\label{eq:gapchange}
\end{equation}
Equivalently, $\Gamma_q$ compares fine-tuning gains with
and without audio. We compute all four scores using
the same source-video bootstrap resamples, obtaining
paired confidence intervals for each metric.

\begin{table}[ht]
\centering
\caption{Changes in the performance gain from audio after LoRA fine-tuning (Eq.~\ref{eq:gapchange}) on matched held-out clips. Positive values mean a larger AV-minus-V gap. Intervals use 10{,}000 paired resamples of the 91 test-source videos.}
\label{tab:gapchangemain}
\footnotesize
\setlength{\tabcolsep}{3pt}
\renewcommand{\arraystretch}{1.12}
\begin{tabular}{lll}
\toprule
Model & Metric & $\Gamma_q$ [95\% CI] \\
\midrule
Qwen2.5-Omni & ALL F$_1$ & +0.041 [0.003,0.081] \\
& Audio recall & +0.126 [0.065,0.188] \\
& \aa\ F$_1$ & -0.003 [-0.127,0.128] \\
\midrule
Qwen3-Omni-Instruct & ALL F$_1$ & -0.018 [-0.051,0.012] \\
& Audio recall & +0.034 [-0.038,0.102] \\
& \aa\ F$_1$ & +0.054 [-0.061,0.169] \\
\bottomrule
\end{tabular}
\vspace{-.1in}
\end{table}

\smallskip 

\noindent \textbf{Improved sound recognition does not
establish larger \aa\ gains from audio.}
For Qwen2.5-Omni, fine-tuning increases the audio-class
recall gap by $+0.126$ $[0.065,0.188]$
(Table~\ref{tab:gapchangemain}), indicating greater
benefit from audio for recovering sound classes.
In contrast, its \aa\ gap change is $-0.003$
$[-0.127,0.128]$, consistent with the nearly equal \aa\
improvements with and without audio. For
Qwen3-Omni-Instruct, none of the three gap-change
intervals excludes zero. For both models, the direction of
change in the \aa\ performance gain from audio remains unresolved.
\par\endgroup

\vspace{-.1in}
\section{Conclusion}
\label{sec:conclusion}

We introduced \avsg\ to evaluate how reliably omni-modal
models generate audiovisual scene graphs. Across twelve
configurations, relation recovery remains a bottleneck.

Every model scores lower on edges than nodes.
Gemini-3.1-Pro predicts dialogue more accurately than
reactions, with a substantial dialogue gain from audio.
LoRA improves graph accuracy with both audiovisual and
video-only inputs on held-out clips, while its effect on the
\aa\ performance gain from audio remains inconclusive.
These findings identify relation recovery and effective use
of acoustic evidence as complementary goals for developing
reliable audiovisual graph summaries.

\section{Discussion and Future Work}
\label{sec:discussion}

\noindent\textbf{Beyond recognition toward relational audio-visual intelligence.}
Our results reveal a substantial gap between recognizing
entities and sounds and understanding how they relate.
Bridging this gap requires models to move beyond identifying
what is present toward reasoning about which entities
interact, what produces a sound, and how audible events
relate to one another. Audio-visual scene graphs provide
an explicit representation of these relationships,
offering a foundation for structured multimodal reasoning
and interpretable scene understanding.

\vspace{1.5mm}
\noindent\textbf{Learning to reason with acoustic evidence.}
Improved graph accuracy does not necessarily imply
more effective use of audio. Future models should learn
to ground relational predictions in complementary
visual and acoustic evidence rather than relying on
visual context or learned priors alone. Training with
matched scenes that differ in their acoustic content
could help models distinguish visually plausible
relationships from those supported by sound.
This direction could advance evidence-grounded
audio-visual reasoning beyond multimodal recognition.

\vspace{1.5mm}
\noindent\textbf{Toward dynamic and grounded audio-visual understanding.}
AVSG currently captures clip-level relationships without
explicit spatial or temporal grounding. Extending scene
graphs with source identities, temporal dynamics, and
event-level correspondence could enable models to
track evolving interactions and reason about their
connections across modalities. Such representations
could advance compositional reasoning and support
more comprehensive understanding of complex
real-world interactions.

\clearpage
\pdfbookmark[1]{LLM Usage Statement}{llm-usage}
\section*{LLM Usage Statement}
Gemini 3.1 Pro generated candidate annotation graphs and Qwen3-Omni assisted clip screening; humans made the final annotation and selection decisions, as described in the paper. The evaluated omni-modal models are research subjects. ChatGPT and OpenAI Codex assisted with manuscript restructuring and language editing, \LaTeX{} preparation, analysis-code development, and figure preparation. The reported human judgments were collected from participants and were not generated by these tools. The authors are responsible for verifying the text, code, results, citations, and scientific interpretations.

\pdfbookmark[1]{References}{bibliography}
{\small\bibliographystyle{ieeenat_fullname}\bibliography{references}}
\clearpage
\appendix
\setcounter{table}{0}
\setcounter{figure}{0}
\setcounter{equation}{0}
\renewcommand{\thetable}{S\arabic{table}}
\renewcommand{\thefigure}{S\arabic{figure}}
\renewcommand{\theequation}{S\arabic{equation}}
\renewcommand{\theHtable}{appendix.table.\arabic{table}}
\renewcommand{\theHfigure}{appendix.figure.\arabic{figure}}
\renewcommand{\theHequation}{appendix.equation.\arabic{equation}}
\addtocontents{toc}{\protect\setcounter{tocdepth}{2}}
\renewcommand{\contentsname}{Appendix contents}
\raggedbottom
\pdfbookmark[0]{Appendix contents}{appendix-contents}
\tableofcontents

% ═════════════════════════════════════════════════════════════
% APPENDIX
% ═════════════════════════════════════════════════════════════

\section{Vocabulary and Annotation Rules}

\subsection{Vocabulary and Substitution Table}
\label{app:vocab}

\begin{refbox}{Visual classes (74)}
\footnotesize
\emph{People (8):} man, woman, boy, girl, baby, crowd, band, team.\\
\emph{Animals (5):} dog, cat, horse, bird, cow.\\
\emph{Objects (41):} phone, camera, microphone, guitar, ball, board, book, cup, bottle, bowl, food, bag, box, paper, drum, gun, rod, rope, bat, toy, plate, spoon, knife, brush, flag, piano, card, can, scissors, dumbbell, shoe, flute, pen, trumpet, violin, fish, sword, axe, pan, hammer, accordion.\\
\emph{Vehicles (5):} car, motorcycle, bicycle, boat, bus.\\
\emph{Furniture (5):} chair, bed, desk, door, window.\\
\emph{Scene (9):} screen, sign, water, grass, tree, field, court, fire, building.\\
\emph{Body (1):} hand (only when the person is off-screen).
\end{refbox}

\begin{refbox}{Audio classes (36)}
\footnotesize
\emph{Human voice (9):} male\_speech, female\_speech, laughter, crying, male\_singing, female\_singing, child\_singing, panting, coughing.\\
\emph{Music, visible instrument (7):} guitar\_sound, piano\_sound, drum\_sound, violin\_sound, trumpet\_sound, flute\_sound, accordion\_sound.\\
\emph{Background (3, always isolated):} background\_music, background\_sound, sound\_effect.\\
\emph{Crowd (2):} crowd\_sound, applause.\\
\emph{Animal (3):} bark, meow, chirp.\\
\emph{Mechanical (8):} engine, footstep, phone\_ring, whistle, gunshot, splash, door\_sound, crashing\_sound.\\
\emph{Environment (2):} wind, rain.\\
\emph{Contact (2):} crinkling, scraping.
\end{refbox}

\begin{refbox}{Relation vocabulary (53 family-typed relations)}
\footnotesize
\emph{\vv{} action (22):} eating, drinking\_from, filming, aiming\_at, fishing, riding, swimming\_in, hitting, kicking, throwing, playing\_with, playing, pointing\_at, wearing, holding, sitting\_on, standing\_on, lying\_on, watching, walking\_toward, walking\_through, touching.\\
\emph{\vv{} spatial (6):} inside, on, above, surrounded\_by, in\_front\_of, next\_to.\\
\emph{\va{} (23):} singing, crying, laughing, panting, coughing, speaking, playing, hitting, kicking, cheering, scraping, crinkling, clapping, barking, meowing, chirping, splashing, pouring, revving, slamming, clicking, stepping, ringing.\\
\emph{\aa{} (2):} in\_dialogue\_with, responds\_to.
\end{refbox}

\begin{refbox}{Substitution table (excerpt)}
\footnotesize
banjo/ukulele/bass\,$\to$\,guitar; cello/double bass\,$\to$\,violin; saxophone\,$\to$\,trumpet; keyboard\,$\to$\,piano; basketball/soccer ball\,$\to$\,ball; TV/laptop/monitor\,$\to$\,screen; train/subway\,$\to$\,bus; truck\,$\to$\,car; skateboard/surfboard/sled\,$\to$\,board; wok/skillet\,$\to$\,pan; lake/river/pond\,$\to$\,water; bucket/pot/kettle\,$\to$\,bowl; golf club/hockey stick\,$\to$\,bat; gavel/mallet\,$\to$\,hammer.\\[2pt]
The full table (24 rows) ships with the rubric and appears verbatim in the model prompt.
\end{refbox}

\begin{refbox}{Edge conventions}
\footnotesize
Most-specific edge wins, with explicit subsumptions: eating/drinking\_from/fishing $\supset$ holding; swimming\_in $\supset$ inside; holding $\supset$ touching; sitting\_on/standing\_on/lying\_on $\supset$ on. Action edges beat spatial edges. \va{} runs from the visible agent; instrument-playing edges originate at the human rather than the instrument; sounds that merely co-occur receive no \aa{} edge. \texttt{riding} applies to horses/motorcycles/bicycles; people in cars are \texttt{inside}. \texttt{watching} is never used between conversation partners (that is \aa{} \texttt{in\_dialogue\_with} on their speech nodes) and never crowd$\to$performer (\texttt{in\_front\_of} from the performer replaces it). \texttt{filming} requires a visible hand-held camera.\\[2pt]
\emph{Blocklisted relations (models must never use):} behind, under, beneath, below, looking\_at, vocalizing, striking, strumming, surrounding, shouting, shooting, dancing.
\end{refbox}

\paragraph{Prompt--vocabulary consistency.}
The frozen prompt describes eight verbs as dual-purpose \vv/\va, whereas the implemented vocabulary lists only \texttt{playing}, \texttt{hitting}, and \texttt{kicking} in both families. The five vocal verbs have audio targets in the gold. Across the stored benchmark predictions, vocal-verb \vv\ edges constitute $0.0\%$ of predicted \vv\ edges for Gemini and Qwen3-think, at most $0.6\%$ for the intermediate configurations, and $2.7\%$ and $2.5\%$ for OmniVinci and video-SALMONN~2+, respectively. We preserve the exact evaluated prompt in Appendix~\ref{app:prompt}; this discrepancy is a prompt limitation rather than an unreported correction to model outputs.

\begin{refbox}{Key annotation rules}
\footnotesize
Age split: baby (0--2), boy/girl (2--12), man/woman (13+). One node per instrument type. Clothing and jewelry are attributes of the person, never nodes. Microphone only when hand-held. Group nodes (crowd/band/team) when members are interchangeable; individuals when roles are distinct.
\end{refbox}

% ─────────────────────────────────────────────────────────────
\subsection{Dataset Construction and Statistics}
\label{app:pipeline}

% ═════════════════════════════════════════════════════════════
\begin{figure*}[!t]
\centering
\includegraphics[width=\textwidth]{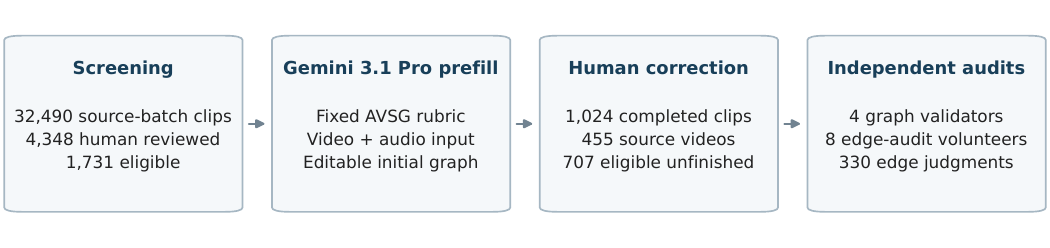}
\caption{The \avsg\ construction pipeline. Model-assisted screening is followed by manual eligibility review and correction of Gemini-3.1-Pro prefills. Among 1{,}023 recoverable original prefills, 958 graphs differ from gold (93.65\%) and 1{,}655 of 4{,}429 gold edges are absent (37.37\%), including vocabulary changes. Screening counts, independent quality checks, and source-controlled edit analysis appear below and in Appendices~\ref{app:validation} and~\ref{app:editstats}.}
\label{fig:pipeline}
\end{figure*}
% ═════════════════════════════════════════════════════════════

\paragraph{Download and cutting.}
Each source video is downloaded once as a single pre-muxed progressive stream ($\leq$480p, audio and video in one container), and clips are cut locally with a full re-encode of both streams (\texttt{libx264}/\texttt{aac}, CRF~18) at 0.1\,s precision. Re-encoding from an already-muxed source is what keeps audio, video, and annotation timestamps mutually aligned; an earlier pipeline that cut sections at download time with forced keyframes shifted the clip-internal timeline and was abandoned. Clips inherit LongVALE's human-verified segment boundaries verbatim; no re-segmentation is performed.

\paragraph{Source-video consent and privacy.}
The source material consists of publicly available YouTube videos previously curated by LongVALE. We did not obtain additional consent from individuals depicted in those videos. We release clip identifiers and timestamps so readers can locate the source material. We do not redistribute the videos. The task uses class labels and descriptive attributes and does not require face recognition or speaker identification.

\paragraph{Audio-salient selection and complete accounting.}
Qwen3-Omni-30B-A3B-Thinking \citep{qwen3omni} screened for a visible sound source and an additional audible event, with background music and voice-over insufficient to establish audio richness. This selects an audio-salient LongVALE subset; it is not a representative sample of all source videos. The recovered metadata contains 88{,}191 clips in 73 batches, while the released data comes from batches 1--27 (32{,}490 clips). Table~\ref{tab:filterfunnel} separates screening records from manual decisions. Humans reviewed all 4{,}348 candidates and accepted 1{,}731. The queue identity and complete review coverage were confirmed by the annotating author after reconstruction from retained files and the later screening trash directories; the rejection count is the difference between reviewed and accepted totals, not a recovered per-action log.

\begin{table}[t]
\centering\small
\setlength{\tabcolsep}{3pt}
\begin{tabular}{lrrrr}
\toprule
v3 record & Source & Reviewed & Accept & Reject \\
\midrule
KEEP & 4{,}260 & 4{,}260 & 1{,}730 & 2{,}530 \\
REJECT & 22{,}104 & 0 & 0 & 0 \\
No record & 6{,}126 & 88 & 1 & 87 \\
\midrule
Total & 32{,}490 & 4{,}348 & 1{,}731 & 2{,}617 \\
\bottomrule
\end{tabular}
\caption{Screening and manual-review accounting for source batches 1--27. Missing v3 records do not imply acceptance or rejection by another screening version.}
\label{tab:filterfunnel}
\end{table}

A later v4 pass re-screened 309 queued clips (70 KEEP, 239 REJECT); these are overlapping records, not a further disjoint stage in the table. Humans accepted 50 v4 rejects, 22 of which are released. Thus manual review rejected 2{,}530/4{,}260 v3 KEEPs (59.4\%) and could override model rejection. Annotation stopped after approximately 1k completed graphs within the available time: 1{,}024 were released and 707 remained eligible but unfinished. The latter are not filtering rejections, and the released set is not claimed to be a random sample of the accepted pool. No duration filter was applied.

\paragraph{Annotation interface and workflow.}
Annotation happens in a web tool showing the clip (with audio), the read-only source caption, a JSON editor prefilled with the candidate graph, and a live graph visualization (visual nodes blue, audio nodes orange, edge families color-coded) that re-renders on every edit. The tool rejects invalid JSON on save. Node controls assign modality-prefixed identifiers and renumber nodes; edge controls select existing endpoints, and deleting a node removes its incident edges. Annotation was performed by a team of eight trained annotators (seven undergraduate classmates and one graduate-student author), all working from the same written rubric. The undergraduate annotators were recruited through personal outreach on the same university campus; participation was entirely voluntary and based on informed consent, and they received no financial compensation. The characteristics relevant to the annotation setting were the annotators' student status and shared university setting; no additional demographic attributes were collected. A one-week calibration pilot showed where new annotators disagree over a vocabulary of 110 classes and 53 relations; those disagreements drove rubric revisions, and two corpus-wide passes checked consistency across annotators. The released gold passes the automatic vocabulary, node-budget, and background-isolation checks. The graph-level validation and subsequent blinded edge audit assess annotation quality at different granularities (Appendix~\ref{app:validation}); neither establishes the absence of shared annotation or recruitment bias.

\paragraph{Rubric development.}
The rubric grew together with the annotation over 29 versions before being frozen: the vocabulary settled (classes added for things that appear often, unused classes removed), \aa{} relations were added mid-project once dialogue structure proved common, the node target was set to match what annotators actually produced, and the final version fixed the hard 2--10 cap. The frozen rubric ships with the dataset and forms the basis of the benchmark prompt (Appendix~\ref{app:prompt}).

\begin{table}[t]
\centering
\small
\setlength{\tabcolsep}{1.8pt}
\begin{tabular}{lr|lr|lr}
\toprule
\multicolumn{2}{c|}{Visual nodes} & \multicolumn{2}{c|}{Audio nodes} & \multicolumn{2}{c}{Edges} \\
\midrule
man & 738 & male\_speech & 736 & speaking & 1{,}066 \\
woman & 400 & female\_speech & 434 & holding & 512 \\
crowd & 239 & backgr.\_music & 256 & in\_dialogue & 389 \\
guitar & 103 & crowd\_sound & 162 & next\_to & 375 \\
car & 94 & male\_singing & 119 & in\_front\_of & 321 \\
band & 94 & laughter & 109 & playing (\vv) & 248 \\
boy & 83 & guitar\_sound & 97 & playing (\va) & 243 \\
food & 80 & backgr.\_sound & 90 & singing & 151 \\
drum & 72 & drum\_sound & 71 & inside & 143 \\
microphone & 70 & applause & 54 & laughing & 112 \\
\bottomrule
\end{tabular}
\caption{Most frequent gold classes and relations. The distribution is long-tailed (all 110 classes, all 50 relation names, and 52 of the 53 family-typed relations are attested) with people and speech most frequent, which is why we report per-family scores rather than one pooled score that the frequent classes would dominate.}
\label{tab:freq}
\end{table}

\begin{table}[t]
\centering
\small
\setlength{\tabcolsep}{4pt}
\begin{tabular}{lr}
\toprule
Clips (source videos) & 1{,}024 (455) \\
Duration median / total & 14.0\,s / 7.96\,h \\
\midrule
Nodes (visual / audio) & 5{,}297 (2{,}846 / 2{,}451) \\
Edges (\vv{} / \va{} / \aa) & 4{,}433 (2{,}084 / 1{,}896 / 453) \\
Node classes attested & 74/74 vis., 36/36 aud. \\
Out-of-vocabulary nodes & 0 \\
\midrule
Clips w/ duplicate-class nodes & 331 (32.3\%) \\
Clips w/ $\geq$1 \aa\ edge & 395 (38.6\%) \\
Isolated audio nodes (degree 0) & 480 (19.6\%) \\
Audio without incoming \va & 602 (24.6\%) \\
\bottomrule
\end{tabular}
\caption{Gold composition. Duplicate-class nodes create ambiguity among class-consistent mappings. Of 602 audio nodes without an annotated visual-source link, 480 are fully isolated and 122 participate in \aa\ relations. A \va\ link is not required for every sound.}
\label{tab:stats}
\end{table}

\paragraph{Additional gold statistics.}
Table~\ref{tab:stats} summarizes gold composition and Table~\ref{tab:freq} lists the most frequent classes and relations. Captions average 36.6 words (median 34), and 50.0\% mention sound explicitly. The clips total 7.96\,h across 455 source videos (2.25 clips per source on average). Every node carries a free-text attribute.

\subsection{Scope and Limitations}
\label{app:scope}
\label{sec:limitations}
Our conclusions concern class-typed graph agreement on an
audio-salient LongVALE subset. The metric ignores same-class
instance identity, and \aa\ relations summarize clips without
timestamps. References were corrected from Gemini-3.1-Pro
prefills. The analysis in Appendix~\ref{app:editstats} examines
model performance on relations absent from those drafts.
Single-reference matching can miss valid alternatives, as
shown by the unmatched-edge audit in Appendix~\ref{app:edgeaudit}.
Instance tracks, event times, and multiple references would
extend the representation and evaluation. Data provenance and
human-participation details appear in Appendix~\ref{app:pipeline}.

\subsection{Ethics Statement}
\label{sec:ethics}

\paragraph{Source media and release.}
\avsg uses YouTube videos previously curated by LongVALE. The data package contains clip identifiers, timestamps, captions, graph annotations, and evaluation outputs; it does not redistribute the videos. We did not obtain additional consent from individuals depicted in the source media. The task uses coarse entity classes and descriptive attributes and does not require face recognition or speaker identification. Source-media access remains subject to the original platform and dataset terms. The annotations are released under Creative Commons Attribution-NonCommercial 4.0 (CC BY-NC 4.0). The \href{\AVSGRepositoryURL/blob/main/data/LICENSE}{dataset terms} also prohibit surveillance, biometric identification, and identifying or tracking individuals in the source videos.

\paragraph{Human participation.}
Gold annotation involved seven undergraduate volunteers and one graduate-student author. The undergraduate annotators and four graph-level validators participated voluntarily with informed consent and received no financial compensation. A subsequent blinded edge audit involved eight non-author student volunteers at the same university, with no research collaboration with the authors; none had annotated gold or seen the original prefills. The eight additional edge-audit volunteers likewise gave informed consent for their judgments to be used in this research and received no financial compensation. We report participant groups and aggregate judgments without identifying individual volunteers. Protocols, recruitment context, and the distinction between graph acceptability and edge correctness are described in Appendix~\ref{app:validation}.

\paragraph{Intended use.}
The benchmark is intended for research on structured audiovisual scene understanding. Its coarse labels, audio-salient selection, single references, and shared annotation conventions limit generalization. Potential downstream surveillance or profiling applications raise concerns beyond the scope of this evaluation.

\section{Reference Quality and Provenance}

% ─────────────────────────────────────────────────────────────
\subsection{Prefill-to-Gold Edit Analysis}
\label{app:editstats}
All annotation prefills were produced by Gemini-3.1-Pro \citep{gemini31pro}, using an earlier prompt and vocabulary. We compare against the three original annotation batches, rather than mixed recovered intermediate versions. One saved response is empty, leaving 1{,}023 comparable clips; that clip has four gold edges and no \aa\ edge. Thus the analysis covers 4{,}429 gold edges and all 453 gold \aa\ edges.

\paragraph{Edit extent and provenance.}
At the class/structure level, 958/1{,}023 graphs differ from the original prefill (93.65\%). Full-graph alignment finds 1{,}655/4{,}429 gold edges absent from it (37.37\%) and 2{,}774 retained. These differences include vocabulary changes; they are not a count of independently authored semantic corrections. The source-controlled reconstruction replaces earlier counts computed from mixed intermediate files. Using the same reconstruction and full-graph alignment partitions \aa\ into 267 retained and 186 absent edges (163 dialogue, 23 reaction).

\paragraph{Recall on prefill-absent relations.}
We fix the gold indices classified as prefill-absent, then count each model's matches to those indices under its original full-graph alignment; we do not realign separately to maximize subset recall. Table~\ref{tab:provdecomp} reports all raw configurations. Gemini-3.1-Pro recovers 99/186 absent \aa\ edges (53.2\%), versus 31/186 (16.7\%) for the strongest open model on this subset, Qwen2.5-Omni. Thus the cross-family difference extends to relations absent from the prefill. This analysis does not remove possible shared labeling preferences or establish an unbiased ranking: annotators still started from Gemini graphs, and the same rubric was used throughout.

\begin{table}[t]
\centering\small
\setlength{\tabcolsep}{3pt}
\begin{tabular}{lrrr}
\toprule
Model (raw) & Absent TP & Absent R & Retained R \\
\midrule
Gemini-2.5-Pro & 86/186 & 0.462 & 0.730 \\
Gemini-3.1-Pro & 99/186 & 0.532 & 0.824 \\
Gemini-3.5-Flash & 74/186 & 0.398 & 0.715 \\
InteractiveOmni & 7/186 & 0.038 & 0.060 \\
MiniCPM-o-4.5 & 2/186 & 0.011 & 0.015 \\
Nemotron-3 (think) & 11/186 & 0.059 & 0.094 \\
Nemotron-3 (instruct) & 10/186 & 0.054 & 0.097 \\
OmniVinci & 1/186 & 0.005 & 0.004 \\
Qwen2.5-Omni & 31/186 & 0.167 & 0.281 \\
Qwen3-Omni (instruct) & 0/186 & 0.000 & 0.011 \\
Qwen3-Omni (think) & 13/186 & 0.070 & 0.116 \\
video-SALMONN~2+ & 8/186 & 0.043 & 0.172 \\
\bottomrule
\end{tabular}
\caption{\aa\ recall under the original full-graph alignment, split using the original annotation prefills. Retained recall uses 267 edges. This is a provenance-based diagnostic, not independent annotation accuracy.}
\label{tab:provdecomp}
\end{table}

\subsection{Graph-level validation}
\label{app:validation}

Four validators, none involved in gold annotation or previously exposed to prefills, were recruited through personal outreach and participated voluntarily with informed consent and no financial compensation. They viewed the clip with audio, source caption, node/edge listing, and rendered graph. Each chose \emph{Agree}, \emph{Disagree}, or \emph{Skip-unsure}; Disagree additionally requested an error category. Instructions asked whether the graph captured the clip's main idea, allowed the rubric's class substitutions, and did not require agreement on attribute wording. Two disjoint 60-clip sets were each assigned to two validators. The reported acceptance rate excludes skipped judgments and measures acceptability of a shown graph, not independent graph-generation accuracy.

\begin{table}[t]
\centering
\small
\setlength{\tabcolsep}{3.5pt}
\begin{tabular}{lccc}
\toprule
Scope & Judged & Accept.\ \% & Wilson 95\% CI \\
\midrule
Set 1 (60 clips $\times$ 2) & 119 & 95.8 & $[90.5, 98.2]$ \\
Set 2 (60 clips $\times$ 2) & 117 & 94.0 & $[88.2, 97.1]$ \\
\textbf{Pooled} & \textbf{236} & \textbf{94.9} & $[\mathbf{91.3, 97.1}]$ \\
\midrule
\multicolumn{4}{l}{Within-pair agreement (Gwet's AC1): 0.945 / 0.861} \\
\multicolumn{4}{l}{Consensus acceptance (both validators agree): 90.5\%} \\
\bottomrule
\end{tabular}
\caption{Validation study results: 4 validators, 2 per disjoint 60-clip set, full within-pair overlap.}
\label{tab:valdetail}
\end{table}

\paragraph{Graph-level results and interpretation.}
There were 224 Agree judgments among 236 non-skipped judgments (94.9\%; Table~\ref{tab:valdetail}). The 12 Disagree judgments concerned 11 clips and were categorized as visual-node selection (11) or an audio node (1). Flagged annotations were corrected and retained. Absence of an edge-error category in this accept/reject study does not measure edge accuracy. The Wilson intervals summarize judgments under a binomial calculation; judgments share clips and validators, so they are not cluster-adjusted population intervals.

\paragraph{Agreement versus correctness.}
Independent graph creation can yield different valid selections under the node budget. We therefore used accept/reject validation to assess reference acceptability, with Gwet's AC1 for within-pair agreement under the skewed response distribution. This choice does not remove acceptance bias. The separate edge audit below provides more targeted evidence; neither study estimates a human performance ceiling.

% ─────────────────────────────────────────────────────────────

\subsection{Blinded Edge Audit}
\label{app:edgeaudit}
Eight non-author student volunteers at our university, with no research collaboration with the authors, independently assessed 135 relations. None had annotated the gold or seen the original prefills. All eight gave informed consent for their judgments to be used in this research and received no financial compensation. A fixed task set contained all 114 gold edges in 24 random clips stratified by \aa\ presence, plus 21 sampled unmatched model edges. We selected 12 clips without replacement from each stratum: 395 clips with at least one gold \aa\ edge and 629 without (seed 20260918). The 24 clips came from 22 source videos.

\paragraph{Presentation and judgments.}
Each task displayed the clip and one relation, with endpoint classes and attributes and a relation-specific rubric sentence. Participants chose \emph{Correct}, \emph{Incorrect}, or \emph{Cannot tell}; Correct required media-supported endpoints, relation, and direction under the rubric. Gold/model provenance, other participants' answers, model scores, and reference captions were hidden. No answer was preselected and no target acceptance rate was given. Participants were instructed to watch/listen to the clip and judge independently. Local recruitment and displayed candidate relations remain features of this study; blinding and fixed criteria reduce specific sources of influence rather than guarantee unbiased judgments.

\paragraph{Coverage and aggregation.}
Seven volunteers completed 45 tasks each and one completed 15, yielding 330 judgments. All available judgments were retained, including partial responses; no participant was excluded by speed or acceptance rate. An additional cohort assessed the same fixed tasks, not only disputed items. Each edge consequently had two or three raters (75 edges with two, 60 with three; mean 2.44). We report the strict descriptive criterion that every available judgment must be Correct; uncertainty stays in the denominator. Excluding the partial participant leaves the reported gold and unmatched-edge counts unchanged.

\begin{table}[t]
\centering\small
\begin{tabular}{lrr}
\toprule
Gold family & Unanimous Correct / audited & Rate \\
\midrule
\vv & 52/56 & 92.9\% \\
\va & 42/46 & 91.3\% \\
\aa & 12/12 & 100.0\% \\
\midrule
Total & 106/114 & 93.0\% \\
Design-weighted & --- & 91.0\% \\
\bottomrule
\end{tabular}
\caption{Blinded audit of existing gold relations. Unanimous Correct requires all two or three available raters to accept the edge. The 12 audited \aa\ edges comprise 10 dialogue and two reaction edges; this small sample does not establish perfect corpus accuracy.}
\label{tab:edgeauditdetail}
\end{table}

For sampled gold edge $e$, write $z_e=1$ when all judgments are Correct and $0$ otherwise. With clip inclusion probability $\pi_e=12/395$ or $12/629$ for the two strata, respectively, the design-weighted support rate is
\begin{equation}
\widehat q=\frac{\sum_e z_e/\pi_e}{\sum_e 1/\pi_e}=0.910.
\label{eq:auditweighted}
\end{equation}
The two strata in Eq.~\ref{eq:auditweighted} contribute 67/67 and 39/47 unanimously supported gold edges. Eight non-unanimous edges occur in five clips; disagreement or uncertainty is not by itself a confirmed annotation error. The audit validates sampled existing relations, not reference completeness, independent graph generation, or a human ceiling. We report counts rather than a binomial interval that would ignore clip sampling and unequal inclusion probabilities.

\paragraph{Valid unmatched predictions.}
For each sampled clip, we randomly assigned one of Gemini-3.1-Pro and Qwen3-Omni-think, balanced over clips, then uniformly sampled at most one unmatched prediction from the assigned model. Three empty candidate pools were left empty, yielding 10 and 11 relations, respectively. These were mixed with gold tasks under the same blinded protocol. Table~\ref{tab:unmatchedaudit} gives the sampled counts alongside full-corpus unmatched totals. Valid alternatives show that single-reference exact matching can penalize supported relations. The small, stratified, clip-first sample does not estimate a corrected F$_1$ or establish how rankings would change under multiple references.

\begin{table}[t]
\centering\small
\setlength{\tabcolsep}{3pt}
\begin{tabular}{lrr}
\toprule
Model (raw) & Corpus unmatched & Correct / audited \\
\midrule
Gemini-3.1-Pro & 2{,}233 & 6/10 \\
Qwen3-Omni-think & 1{,}990 & 5/11 \\
\bottomrule
\end{tabular}
\caption{All-rater support for sampled unmatched predictions. ``Correct'' uses the same unanimity rule as Table~\ref{tab:edgeauditdetail}. Corpus totals are 5{,}002 predicted minus 2{,}769 matched edges for Gemini and 3{,}968 minus 1{,}978 for Qwen.}
\label{tab:unmatchedaudit}
\end{table}

\subsection{Annotation and Audit Interfaces}
\label{app:interfaces}

\begin{figure*}[t]
\centering
\includegraphics[width=\textwidth]{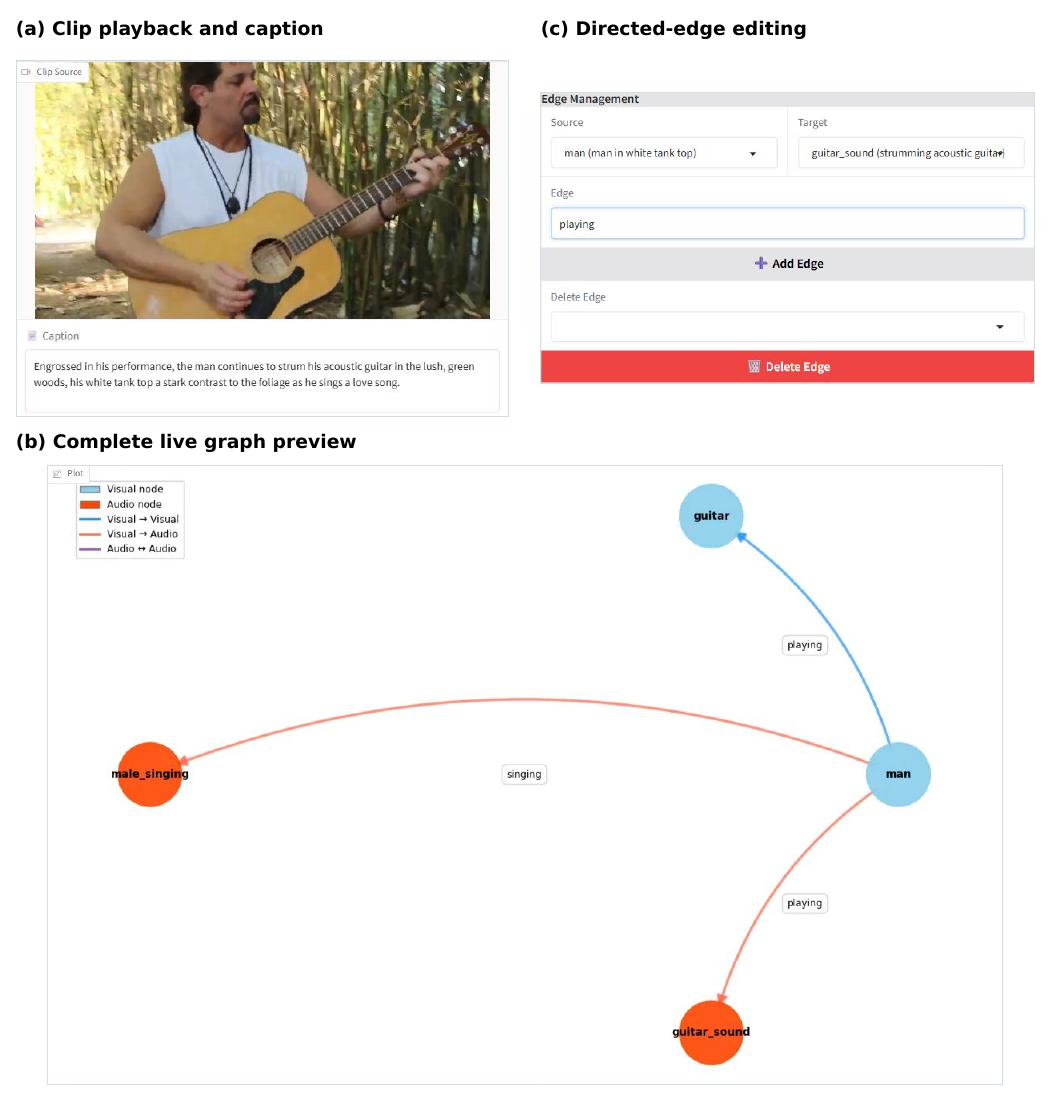}
\caption{The annotation interface with a released gold example loaded. Video playback and the caption support inspection, the live graph shows all four nodes and three edges, and directed-edge controls allow direct correction. These are cropped panels rearranged for readability. The tool's original colors are retained.}
\label{fig:annotationui}
\end{figure*}

\begin{figure*}[t]
\centering
\includegraphics[width=\textwidth]{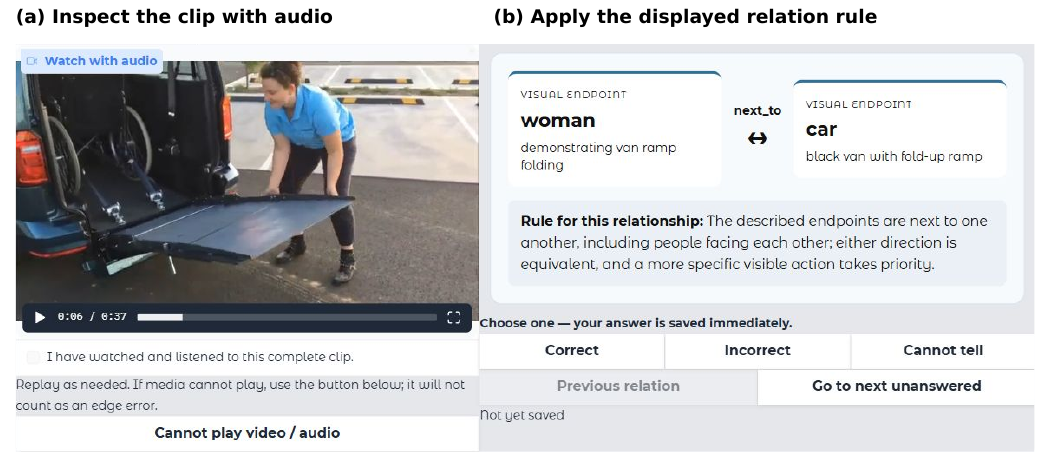}
\caption{The blinded edge-audit interface. Each item pairs video/audio playback with endpoint classes and attributes, a relation, and its one-sentence rubric rule. Correct, Incorrect, and Cannot tell are separate choices, with no default selection. Reference/model provenance, reference captions, and other participants' judgments are not shown. The screenshot illustrates the task display before any answer is submitted.}
\label{fig:auditui}
\end{figure*}

The two interfaces serve different roles. Annotators inspect a clip while editing its candidate graph; auditors inspect a single relation and apply the displayed rule. Figures~\ref{fig:annotationui} and~\ref{fig:auditui} show the actual tools, replayed locally with existing data for illustration. Interface panels are cropped and arranged for legibility; these screenshots record no new research judgments.

\section{Metric: Formal Definition}
\label{app:metricformal}

This appendix gives the formal statement of the metric summarized in \S\ref{sec:metric}.

\paragraph{Notation.}
For a clip, let the gold graph be $G = (N, E)$ and the prediction $\hat{G} = (\hat{N}, \hat{E})$. Every node $n$ carries a modality $\mu(n) \in \{\mathrm{v}, \mathrm{a}\}$ and a class $\kappa(n)$ from the closed vocabulary; every edge is a triple $(s, r, t) \in N \times \mathcal{R} \times N$. Let $\mathcal{S} \subset \mathcal{R}$ be the symmetric relations.

\paragraph{Nodes.}
Each graph is reduced to a multiset of typed labels $\{(\mu(n), \kappa(n))\}$, and true positives are the multiset intersection,
\begin{equation*}
\mathrm{TP}_{\mathrm{node}} \;=\; \sum_{(m,c)} \min\bigl( \#_{\hat{N}}(m,c),\; \#_{N}(m,c) \bigr),
\end{equation*}
where $\#_{X}(m,c)$ counts nodes of modality $m$ and class $c$ in $X$. Precision, recall, and F$_1$ follow as $P = \mathrm{TP}/|\hat{N}|$, $R = \mathrm{TP}/|N|$, $F_1 = 2PR/(P{+}R)$.

\paragraph{Edges.}
Let $\Sigma$ be the set of partial injective maps $\sigma : \hat{N} \rightharpoonup N$ with $\mu(\sigma(n)) = \mu(n)$ and $\kappa(\sigma(n)) = \kappa(n)$ wherever $\sigma$ is defined. Under a fixed $\sigma$ defined at both endpoints, a predicted edge $(s, r, t) \in \hat{E}$ matches a distinct gold edge $(s', r', t') \in E$ iff
\begin{equation}
r = r' \;\wedge\;
\begin{cases}
\{\sigma(s), \sigma(t)\} = \{s', t'\} & r \in \mathcal{S},\\
(\sigma(s), \sigma(t)) = (s', t') & r \notin \mathcal{S},
\end{cases}
\label{eq:edgematch}
\end{equation}
with each gold edge consumed at most once. Writing $M(\sigma)$ for the maximum number of pairs satisfying Eq.~\ref{eq:edgematch},
\begin{equation}
\mathrm{TP}_{\mathrm{edge}} \;=\; \max_{\sigma \in \Sigma} M(\sigma),
\label{eq:edge}
\end{equation}
with $P = \mathrm{TP}_{\mathrm{edge}}/|\hat{E}|$ and $R = \mathrm{TP}_{\mathrm{edge}}/|E|$.
The constraint set factorizes over (modality, class) groups; the objective couples endpoint classes through edges, and the gold node budget keeps the exact enumeration small.

\paragraph{Alignment and coreference.}
The mapping couples all edge families: splitting one gold \texttt{man} who holds a guitar and speaks into two predicted \texttt{man} nodes cannot match both incident edges. With exactly these two gold and two predicted edges, edge-F$_1$ is $0.5$. Conversely, the class-based alignment cannot distinguish two real people of the same class when their relations can be permuted into agreement. The implementation enumerates class-consistent maps up to a cap of 200{,}000 combinations, with a deterministic greedy fallback for larger predictions. The archived audit identifies four fallback records across the main and no-audio runs. Three have zero predicted edges. The remaining Nemotron-instruct caption prediction has an upper bound of one match from the multiset overlap of typed relation signatures, and its fallback alignment attains one. Thus all four recorded fallback edge counts also attain the exact optimum; the claim follows from these checks, not from the cap being unused.

\paragraph{Aggregation.}
A single mapping $\sigma^\star$ maximizes total matched edges in Eq.~\eqref{eq:edge}; the first encountered optimum is retained on ties. The \vv, \va, and \aa\ true positives are the matches within that same mapping, not independently optimized per-family alignments. The headline \textbf{ALL} score pools $\mathrm{TP}_{\mathrm{node}}+\mathrm{TP}_{\mathrm{edge}}$, predicted count $|\hat N|+|\hat E|$, and gold count $|N|+|E|$. Micro-F$_1$ pools these counts across clips. Macro-F$_1$ averages per-clip scores, excluding empty/empty components, and is reported in Table~\ref{tab:fullpr}.

\paragraph{Sensitivity to alignment ties.}
\label{app:tie_sensitivity}
Exact total-edge matching is invariant to node numbering, but tied optima can
distribute matches differently across relation families. The archived scorer
retains the first optimum under its sorted node-ID enumeration; all reported
family scores use this rule and the original IDs. We checked one deterministic
renaming that reverses gold IDs within every duplicate (modality, class) group
and updates edge endpoints, preserving graph content and leaving predictions
unchanged. Across all 24 raw/caption configurations, Node, Edge, and ALL counts
were unchanged on every clip, so the ALL ranking was unchanged. Family counts
changed in 18/24 configurations, affecting 1--6 clips per affected
configuration. The largest observed family micro-F$_1$ change was 0.004756
(Gemini-2.5-Pro raw, \aa). This is a sensitivity check for one renaming, not a
worst-case bound over all renamings; it does not replace the archived scores.

\paragraph{Why alignment-F$_1$ rather than Recall@$K$.}
Generative models produce an unranked graph of variable size, so the ranked-list convention of Recall@$K$ does not directly apply. F$_1$ accounts for both missing reference items and excess predictions; per-family reporting retains the relation-type distinctions used in scene-graph evaluation \citep{lu2016vrd,tang2020unbiased,wang2024asmv2,cui2025lmmdsgg}. The score measures agreement with one curated, salience-budgeted reference. It does not imply that unreferenced predictions are false: the unmatched-edge audit (Appendix~\ref{app:edgeaudit}) identifies valid alternatives. We therefore do not claim complete annotation of every valid relation or an absolute measure of all scene content.

\paragraph{Known blind spots.}
Because attributes are ignored, same-class instance swaps are invisible: if the driver and passenger (both \texttt{man}) have their speech edges exchanged, the maximizing alignment scores the clip perfectly. Matching is also exact on the relation name: predicting \texttt{holding} where gold has \texttt{eating} earns no credit even though the rubric treats eating as a form of holding, a deliberate choice so that scoring involves no judgment calls \citep[cf.][]{lorenz2024sgbench}. The metric scores classes and relations, not the exact image location of each node; attribute-aware and graded-relation scoring are left to future work.

\section{Extended Related Work}
\label{app:related}

\paragraph{Omni-modal benchmarks.}
Existing benchmarks evaluate complementary aspects of multimodal understanding. OmniBench \citep{li2025omnibench} constructs tri-modal questions where every modality is required and finds most open omni models below 50\% accuracy, with instruction-following degrading in tri-modal contexts, consistent with the format problems we quantify via OOV rates. AV-Odyssey \citep{gong2024avodyssey} reports errors on auditory comparisons such as identifying which of two sounds is louder or higher-pitched. WorldSense \citep{hong2026worldsense} curates strongly audio-visually coupled questions and reports marked drops when audio is removed.
AVUT's text-only audit \citep{yang2025avut}, in which question-only accuracy should be at chance, formalizes the same kind of control that our no-audio test (Appendix~\ref{app:audio}) and caption-lex floor (Appendix~\ref{app:fulltables}) provide for the graph setting. AVHBench \citep{sungbin2025avhbench} shows each modality inducing hallucinations in the other; in \avsg, models without audio still recover many gold sound classes (0.586 audio-class recall for Gemini-3.1-Pro), predicting sounds they cannot hear from visual context. \avsg\ complements these tasks with explicit sound nodes and directly scored graph generation.

\paragraph{MLLMs and scene graphs.}
The All-Seeing Project v2 \citep{wang2024asmv2} trains an MLLM for open-ended image scene-graph generation and observes that exact-match recall protocols under-credit open-ended generation, a concern also relevant to single-reference matching in our setting (\S\ref{sec:metric}). Follow-up analyses of off-the-shelf video LMMs on dynamic SGG \citep{cui2025lmmdsgg} point out the recall-only evaluation tradition and its lack of a precision measure. LLM4SGG \citep{kim2024llm4sgg} uses LLMs to synthesize triplet supervision for specialist SGG models, and TSG-Bench \citep{yang2025tsgbench} benchmarks LLMs at generating scene graphs from text narratives with P/R/F$_1$ scoring; it is structurally the closest evaluation design to ours, but with text input and no perception. None of this work involves audio.

\paragraph{Graphs in audio--visual learning.}
Beyond the works discussed in \S\ref{sec:related}, the successor to AVSGS~\citep{chatterjee2022asmp} extends visual-graph conditioning for audio source separation. Across this line of work, graphs serve as tools for a downstream task; \avsg\ instead makes the joint graph of visual and sound nodes the scored output, against human-reviewed references.

\section{Full Results}
\label{app:fulltables}

\paragraph{Input settings and caption-based checks.}
The main paper reports only the standard video+audio setting. In the
tables below, \textbf{raw} means that the model receives the clip's
video and audio with the shared benchmark prompt and no additional
text. In the appendix-only \textbf{caption} setting, the model receives
the same clip and prompt, with the source LongVALE caption appended to
the user turn as a hint. These captions were inherited from LongVALE
rather than written for \avsg; all decoding and scoring settings remain
unchanged. We report this setting only as a robustness check because
its effects are small and inconsistent. The complete user turns appear
in Appendix~\ref{app:prompt}.

\textbf{Caption-lex} is a separate text-only baseline, not the caption input setting above. It lowercases the caption, extracts letter/underscore tokens, and applies a fixed synonym map before selecting vocabulary classes. The map includes person/guy$\rightarrow$man, people$\rightarrow$crowd, lady$\rightarrow$woman, kid/child$\rightarrow$boy, music/song/singing$\rightarrow$background\_music, truck$\rightarrow$car, and puppy$\rightarrow$dog. It outputs nodes only, without edges, and reaches ALL $0.222$.

\paragraph{Content-free calibration baselines.}
The empty baseline emits no nodes or edges. The frequency template emits \texttt{man}, \texttt{male\_speech}, and \texttt{background\_music}, with one \texttt{speaking} edge from the person to speech, for every clip. The two-speaker template adds \texttt{woman} and \texttt{female\_speech}, a second \texttt{speaking} edge, and \texttt{in\_dialogue\_with} between the speech nodes. These corpus-informed templates do not inspect the input. The one-speaker template scores ALL 0.260 and \aa\ F$_1$ 0.000; the two-speaker template scores ALL 0.326 and \aa\ F$_1$ 0.196 on all 1{,}024 clips. The random baseline uses Python's random generator with seed 0: independently draw 1--3 visual and 1--2 audio classes uniformly with replacement from sorted vocabularies, connect the first visual node to the first audio node with \texttt{speaking}, and, when present, the first two visual nodes with \texttt{next\_to}. Thus its labels are random, but its edge rule is fixed.

% ═════════════════════════════════════════════════════════════
\begin{table}[t]
\centering\small
\setlength{\tabcolsep}{3.5pt}
\begin{tabular}{lrr}
\toprule
Model (raw) & Nodes (\%) & Relations (\%) \\
\midrule
Gemini-2.5-Pro & 0.14 & 0.00 \\
Gemini-3.1-Pro & 0.02 & 0.00 \\
Gemini-3.5-Flash & 0.02 & 0.00 \\
Qwen3-Omni (think) & 2.59 & 0.96 \\
Qwen3-Omni (instruct) & 6.57 & 4.14 \\
Nemotron-3 (think) & 1.40 & 0.42 \\
Nemotron-3 (instruct) & 10.77 & 10.78 \\
Qwen2.5-Omni & 11.44 & 8.80 \\
MiniCPM-o-4.5 & 13.99 & 15.22 \\
InteractiveOmni & 25.48 & 32.08 \\
video-SALMONN~2+ & 35.89 & 29.96 \\
OmniVinci & 13.01 & 8.32 \\
\bottomrule
\end{tabular}
\caption{OOV rates for all 12 raw configurations. Denominators are predicted node occurrences and stored edge-relation occurrences, respectively. A globally in-vocabulary class with the wrong modality is not counted as OOV here.}
\label{tab:diag}\label{tab:oovall}
\end{table}

\paragraph{OOV-only correction bound.}
\label{app:oov}
All models received the same vocabulary; Gemini JSON response mode imposed no class or relation enums. To isolate label validity from graph structure, we allow arbitrary relabeling of OOV classes and relations while fixing IDs, modalities, topology, counts, and existing in-vocabulary labels. The bound also counts edges incident to OOV nodes: Qwen3-think has 153 such edges and 38 OOV-relation edges with one overlap, hence 190 affected edges. Per-clip gold-count caps bound extra node and edge true positives by 129 and 169 in total. With 9{,}405 predicted and 9{,}730 gold items, its possible ALL increase is at most $2(129+169)/(9{,}405+9{,}730)=0.03115$, giving ALL $\leq0.63893$, below Gemini-3.1-Pro's $0.69213$. This is a generous upper bound, not an achieved repaired score; it does not bound changes to decoding, topology, input sampling, or all API effects.

For completeness, let $o_i$ be the OOV node count in clip $i$, and $a_i$ the count of predicted edges with an OOV relation or an OOV endpoint class. Write $T_{N,i},T_{E,i}$ for the original node/edge true positives and $G_{N,i},G_{E,i}$ for gold counts. The maximum additional matches satisfy
\begin{align}
\delta T_{N,i}&\leq\min(o_i,G_{N,i}-T_{N,i}),\notag\\
\delta T_{E,i}&\leq\min(a_i,G_{E,i}-T_{E,i}).
\label{eq:oovbound}
\end{align}
To see the edge bound in Eq.~\ref{eq:oovbound}, restrict any alignment of a corrected graph to originally in-vocabulary nodes. This is an admissible class-preserving partial alignment for the original graph; hence unaffected edges cannot exceed the original optimum. Every additional match must involve one of the $a_i$ affected edges. The bound allows gold-aware, occurrence-specific corrections and need not be attainable simultaneously.

% ═════════════════════════════════════════════════════════════

% ═════════════════════════════════════════════════════════════
\begin{table}[t]
\centering
\small
\setlength{\tabcolsep}{4.0pt}
\begin{tabular}{lcccc}
\toprule
& \multicolumn{2}{c}{Qwen3-Omni} & \multicolumn{2}{c}{Nemotron-3} \\
\cmidrule(lr){2-3}\cmidrule(lr){4-5}
& inst. & think & inst. & think \\
\midrule
ALL (raw) & 0.491 & \best{0.608} & 0.396 & \best{0.550} \\
ALL (caption) & 0.499 & \best{0.594} & 0.411 & \best{0.544} \\
\aa (raw) & 0.012 & \best{0.172} & 0.104 & \best{0.141} \\
\quad AV minus no-audio & 0.012 & 0.051 & 0.044 & 0.035 \\
OOV nodes (\%) & 6.57 & \best{2.59} & 10.77 & \best{1.40} \\
nodes/clip & 5.25 & 5.31 & 7.69 & 5.10 \\
\bottomrule
\end{tabular}
\caption{Thinking vs.\ instruct on two independent families.
ALL is shown for both raw and caption settings; \aa, OOV, and
graph-size diagnostics use the raw setting (gold reference
5.17 nodes/clip). AV minus no-audio is the change in \aa\ F$_1$ under audio removal; it is not a decomposition into perceived and inferred relations.}
\label{tab:think}
\end{table}
% ═════════════════════════════════════════════════════════════

Table~\ref{tab:main} in the main paper gives the complete per-family
\muf for the standard video+audio setting. This appendix adds
behavioral diagnostics (Table~\ref{tab:diag}), the
thinking-vs.-instruct comparison (Table~\ref{tab:think}), the
appendix-only caption robustness check (Table~\ref{tab:fullmicro}),
and a precision/recall decomposition with ALL macro-F$_1$
(Table~\ref{tab:fullpr}). The precision/recall view separates two
error styles in the limited tier: MiniCPM-o's over-generation appears
as node precision $0.23$ against recall $0.53$, while OmniVinci's
under-generation shows the opposite profile
($P{=}0.55$, $R{=}0.29$).

\begin{table*}[t]
\centering
\small
\setlength{\tabcolsep}{4.6pt}
\begin{tabular}{lcccccc|cccccc}
\toprule
& \multicolumn{6}{c|}{\textbf{raw}} & \multicolumn{6}{c}{\textbf{caption}} \\
\cmidrule(lr){2-7}\cmidrule(lr){8-13}
Model & node & \vv & \va & \aa & edge & ALL & node & \vv & \va & \aa & edge & ALL \\
\midrule
Gemini-2.5-Pro & 0.777 & 0.504 & 0.662 & 0.668 & 0.590 & 0.692 & 0.781 & 0.511 & 0.670 & 0.655 & 0.596 & 0.697 \\
Gemini-3.1-Pro & 0.781 & 0.494 & 0.663 & 0.762 & 0.587 & 0.692 & 0.779 & 0.506 & 0.665 & 0.749 & 0.593 & 0.694 \\
Gemini-3.5-Flash & 0.775 & 0.490 & 0.634 & 0.702 & 0.573 & 0.685 & 0.766 & 0.482 & 0.618 & 0.633 & 0.556 & 0.673 \\
Qwen3-Omni (think) & 0.715 & 0.378 & 0.602 & 0.172 & 0.471 & 0.608 & 0.700 & 0.369 & 0.586 & 0.188 & 0.458 & 0.594 \\
Qwen3-Omni (instruct) & 0.635 & 0.222 & 0.459 & 0.012 & 0.320 & 0.491 & 0.629 & 0.259 & 0.459 & 0.008 & 0.336 & 0.499 \\
Nemotron-3 (think) & 0.662 & 0.348 & 0.520 & 0.141 & 0.411 & 0.550 & 0.658 & 0.345 & 0.499 & 0.174 & 0.401 & 0.544 \\
Nemotron-3 (instruct) & 0.501 & 0.184 & 0.328 & 0.104 & 0.246 & 0.396 & 0.536 & 0.173 & 0.343 & 0.104 & 0.241 & 0.411 \\
Qwen2.5-Omni-7B & 0.568 & 0.146 & 0.370 & 0.201 & 0.248 & 0.418 & 0.517 & 0.121 & 0.292 & 0.114 & 0.190 & 0.363 \\
MiniCPM-o-4.5 & 0.318 & 0.115 & 0.305 & 0.024 & 0.175 & 0.265 & 0.353 & 0.123 & 0.312 & 0.052 & 0.188 & 0.290 \\
InteractiveOmni-8B & 0.417 & 0.068 & 0.181 & 0.062 & 0.118 & 0.280 & 0.427 & 0.063 & 0.167 & 0.071 & 0.107 & 0.277 \\
video-SALMONN~2+ & 0.371 & 0.102 & 0.129 & 0.126 & 0.106 & 0.254 & 0.430 & 0.114 & 0.126 & 0.159 & 0.114 & 0.286 \\
OmniVinci & 0.381 & 0.032 & 0.124 & 0.008 & 0.078 & 0.250 & 0.405 & 0.033 & 0.116 & 0.042 & 0.076 & 0.263 \\
\bottomrule
\end{tabular}
\caption{Complete per-family \muf for the video+audio
(raw) setting and the same input with the LongVALE source
caption appended as a hint (caption setting).}
\label{tab:fullmicro}
\end{table*}

\begin{table*}[t]
\centering
\small
\setlength{\tabcolsep}{4.6pt}
\begin{tabular}{lccccc|ccccc}
\toprule
& \multicolumn{5}{c|}{\textbf{raw}} & \multicolumn{5}{c}{\textbf{caption}} \\
\cmidrule(lr){2-6}\cmidrule(lr){7-11}
Model & node P & node R & edge P & edge R & macro & node P & node R & edge P & edge R & macro \\
\midrule
Gemini-2.5-Pro & 0.750 & 0.805 & 0.574 & 0.606 & 0.689 & 0.752 & 0.812 & 0.579 & 0.613 & 0.696 \\
Gemini-3.1-Pro & 0.741 & 0.825 & 0.554 & 0.625 & 0.697 & 0.735 & 0.829 & 0.557 & 0.635 & 0.698 \\
Gemini-3.5-Flash & 0.771 & 0.778 & 0.596 & 0.551 & 0.690 & 0.755 & 0.777 & 0.576 & 0.537 & 0.680 \\
Qwen3-Omni (think) & 0.706 & 0.724 & 0.498 & 0.446 & 0.612 & 0.680 & 0.721 & 0.481 & 0.437 & 0.597 \\
Qwen3-Omni (inst.) & 0.631 & 0.640 & 0.317 & 0.323 & 0.519 & 0.618 & 0.641 & 0.346 & 0.327 & 0.515 \\
Nemotron-3 (think) & 0.666 & 0.657 & 0.434 & 0.391 & 0.553 & 0.659 & 0.657 & 0.421 & 0.382 & 0.550 \\
Nemotron-3 (inst.) & 0.419 & 0.623 & 0.238 & 0.255 & 0.432 & 0.469 & 0.626 & 0.233 & 0.250 & 0.431 \\
Qwen2.5-Omni-7B & 0.566 & 0.570 & 0.235 & 0.263 & 0.431 & 0.494 & 0.542 & 0.172 & 0.211 & 0.379 \\
MiniCPM-o-4.5 & 0.227 & 0.533 & 0.152 & 0.206 & 0.350 & 0.262 & 0.542 & 0.168 & 0.212 & 0.368 \\
InteractiveOmni-8B & 0.388 & 0.450 & 0.109 & 0.128 & 0.303 & 0.394 & 0.466 & 0.095 & 0.123 & 0.294 \\
video-SALMONN~2+ & 0.312 & 0.458 & 0.093 & 0.122 & 0.306 & 0.406 & 0.459 & 0.107 & 0.122 & 0.317 \\
OmniVinci & 0.549 & 0.292 & 0.138 & 0.054 & 0.258 & 0.534 & 0.326 & 0.122 & 0.055 & 0.273 \\
\bottomrule
\end{tabular}
\caption{Precision/recall decomposition and ALL macro-F$_1$ for the raw and caption settings defined above (macro excludes clips where a component is empty in both gold and prediction).}
\label{tab:fullpr}
\end{table*}

% ─────────────────────────────────────────────────────────────
\newcommand{\scoreci}[3]{\begin{tabular}[c]{@{}c@{}}#1\\[-2pt]\mbox{[#2,#3]}\end{tabular}}

\paragraph{Uncertainty for All Benchmark Configurations}
\label{app:fullci}
Tables~\ref{tab:fullci_raw} and~\ref{tab:fullci_caption} report all 24 configurations with pointwise percentile 95\% confidence intervals. We draw 455 source-video clusters with replacement 10{,}000 times (seed 42), include all clips from each drawn source with its sampled multiplicity, and recompute micro-F$_1$ from pooled counts. Paired contrasts use the same weights for both systems. These intervals condition on the curated references, retained predictions, and inference protocol; they quantify source-video sampling variability rather than annotation uncertainty or decoding randomness. No multiplicity correction is applied. The paired raw ALL difference between Gemini-3.1-Pro and Qwen3-think is $0.084$ with CI $[0.067,0.101]$.

\begin{table*}[t]
\centering\small
\setlength{\tabcolsep}{3pt}
\begin{tabular}{lcccccc}
\toprule
Model & Node & \vv & \va & \aa & Edge & ALL \\
\midrule
Gemini-2.5-Pro & \scoreci{0.777}{0.759}{0.793} & \scoreci{0.504}{0.466}{0.541} & \scoreci{0.662}{0.623}{0.698} & \scoreci{0.668}{0.620}{0.713} & \scoreci{0.590}{0.557}{0.620} & \scoreci{0.692}{0.669}{0.714} \\
Gemini-3.1-Pro & \scoreci{0.781}{0.763}{0.798} & \scoreci{0.494}{0.458}{0.529} & \scoreci{0.663}{0.623}{0.700} & \scoreci{0.762}{0.722}{0.799} & \scoreci{0.587}{0.554}{0.618} & \scoreci{0.692}{0.669}{0.715} \\
Gemini-3.5-Flash & \scoreci{0.775}{0.756}{0.794} & \scoreci{0.490}{0.453}{0.525} & \scoreci{0.634}{0.594}{0.673} & \scoreci{0.702}{0.651}{0.748} & \scoreci{0.573}{0.540}{0.605} & \scoreci{0.685}{0.661}{0.708} \\
Qwen3-Omni (think) & \scoreci{0.715}{0.695}{0.734} & \scoreci{0.378}{0.342}{0.414} & \scoreci{0.602}{0.564}{0.638} & \scoreci{0.172}{0.125}{0.221} & \scoreci{0.471}{0.439}{0.503} & \scoreci{0.608}{0.584}{0.631} \\
Qwen3-Omni (instruct) & \scoreci{0.635}{0.609}{0.661} & \scoreci{0.222}{0.178}{0.270} & \scoreci{0.459}{0.416}{0.503} & \scoreci{0.012}{0.000}{0.027} & \scoreci{0.320}{0.279}{0.362} & \scoreci{0.491}{0.458}{0.524} \\
Nemotron-3 (think) & \scoreci{0.662}{0.640}{0.683} & \scoreci{0.348}{0.317}{0.379} & \scoreci{0.520}{0.483}{0.558} & \scoreci{0.141}{0.097}{0.187} & \scoreci{0.411}{0.382}{0.441} & \scoreci{0.550}{0.527}{0.574} \\
Nemotron-3 (instruct) & \scoreci{0.501}{0.464}{0.538} & \scoreci{0.184}{0.154}{0.216} & \scoreci{0.328}{0.290}{0.369} & \scoreci{0.104}{0.072}{0.139} & \scoreci{0.246}{0.218}{0.276} & \scoreci{0.396}{0.369}{0.425} \\
Qwen2.5-Omni & \scoreci{0.568}{0.546}{0.590} & \scoreci{0.146}{0.122}{0.171} & \scoreci{0.370}{0.340}{0.401} & \scoreci{0.201}{0.164}{0.238} & \scoreci{0.248}{0.227}{0.271} & \scoreci{0.418}{0.397}{0.439} \\
MiniCPM-o-4.5 & \scoreci{0.318}{0.275}{0.368} & \scoreci{0.115}{0.096}{0.135} & \scoreci{0.305}{0.273}{0.337} & \scoreci{0.024}{0.008}{0.043} & \scoreci{0.175}{0.155}{0.197} & \scoreci{0.265}{0.237}{0.296} \\
InteractiveOmni & \scoreci{0.417}{0.393}{0.443} & \scoreci{0.068}{0.052}{0.090} & \scoreci{0.181}{0.157}{0.208} & \scoreci{0.062}{0.035}{0.092} & \scoreci{0.118}{0.101}{0.138} & \scoreci{0.280}{0.261}{0.302} \\
video-SALMONN~2+ & \scoreci{0.371}{0.336}{0.408} & \scoreci{0.102}{0.081}{0.126} & \scoreci{0.129}{0.106}{0.153} & \scoreci{0.126}{0.096}{0.156} & \scoreci{0.106}{0.089}{0.123} & \scoreci{0.254}{0.233}{0.277} \\
OmniVinci & \scoreci{0.381}{0.359}{0.403} & \scoreci{0.032}{0.021}{0.045} & \scoreci{0.124}{0.099}{0.154} & \scoreci{0.008}{0.000}{0.020} & \scoreci{0.078}{0.063}{0.095} & \scoreci{0.250}{0.233}{0.268} \\
\bottomrule
\end{tabular}
\caption{All 12 raw configurations: micro-F$_1$ and pointwise 95\% source-video bootstrap intervals.}
\label{tab:fullci_raw}
\end{table*}

\begin{table*}[t]
\centering\small
\setlength{\tabcolsep}{3pt}
\begin{tabular}{lcccccc}
\toprule
Model & Node & \vv & \va & \aa & Edge & ALL \\
\midrule
Gemini-2.5-Pro & \scoreci{0.781}{0.762}{0.798} & \scoreci{0.511}{0.472}{0.548} & \scoreci{0.670}{0.631}{0.706} & \scoreci{0.655}{0.608}{0.698} & \scoreci{0.596}{0.562}{0.627} & \scoreci{0.697}{0.672}{0.720} \\
Gemini-3.1-Pro & \scoreci{0.779}{0.760}{0.797} & \scoreci{0.506}{0.469}{0.542} & \scoreci{0.665}{0.624}{0.704} & \scoreci{0.749}{0.705}{0.789} & \scoreci{0.593}{0.560}{0.625} & \scoreci{0.694}{0.670}{0.718} \\
Gemini-3.5-Flash & \scoreci{0.766}{0.746}{0.785} & \scoreci{0.482}{0.444}{0.519} & \scoreci{0.618}{0.575}{0.660} & \scoreci{0.633}{0.584}{0.678} & \scoreci{0.556}{0.521}{0.589} & \scoreci{0.673}{0.647}{0.697} \\
Qwen3-Omni (think) & \scoreci{0.700}{0.680}{0.719} & \scoreci{0.369}{0.335}{0.403} & \scoreci{0.586}{0.545}{0.627} & \scoreci{0.188}{0.141}{0.236} & \scoreci{0.458}{0.425}{0.490} & \scoreci{0.594}{0.570}{0.618} \\
Qwen3-Omni (instruct) & \scoreci{0.629}{0.604}{0.654} & \scoreci{0.259}{0.226}{0.293} & \scoreci{0.459}{0.417}{0.502} & \scoreci{0.008}{0.000}{0.020} & \scoreci{0.336}{0.304}{0.370} & \scoreci{0.499}{0.471}{0.527} \\
Nemotron-3 (think) & \scoreci{0.658}{0.637}{0.678} & \scoreci{0.345}{0.312}{0.376} & \scoreci{0.499}{0.462}{0.535} & \scoreci{0.174}{0.126}{0.224} & \scoreci{0.401}{0.371}{0.430} & \scoreci{0.544}{0.520}{0.566} \\
Nemotron-3 (instruct) & \scoreci{0.536}{0.507}{0.566} & \scoreci{0.173}{0.145}{0.201} & \scoreci{0.343}{0.310}{0.377} & \scoreci{0.104}{0.070}{0.141} & \scoreci{0.241}{0.216}{0.269} & \scoreci{0.411}{0.386}{0.435} \\
Qwen2.5-Omni & \scoreci{0.517}{0.496}{0.538} & \scoreci{0.121}{0.103}{0.141} & \scoreci{0.292}{0.265}{0.320} & \scoreci{0.114}{0.087}{0.143} & \scoreci{0.190}{0.171}{0.209} & \scoreci{0.363}{0.344}{0.382} \\
MiniCPM-o-4.5 & \scoreci{0.353}{0.309}{0.403} & \scoreci{0.123}{0.103}{0.145} & \scoreci{0.312}{0.277}{0.348} & \scoreci{0.052}{0.027}{0.083} & \scoreci{0.188}{0.165}{0.211} & \scoreci{0.290}{0.261}{0.322} \\
InteractiveOmni & \scoreci{0.427}{0.407}{0.448} & \scoreci{0.063}{0.046}{0.082} & \scoreci{0.167}{0.146}{0.190} & \scoreci{0.071}{0.048}{0.095} & \scoreci{0.107}{0.092}{0.124} & \scoreci{0.277}{0.260}{0.295} \\
video-SALMONN~2+ & \scoreci{0.430}{0.405}{0.456} & \scoreci{0.114}{0.095}{0.133} & \scoreci{0.126}{0.104}{0.149} & \scoreci{0.159}{0.118}{0.199} & \scoreci{0.114}{0.099}{0.130} & \scoreci{0.286}{0.268}{0.305} \\
OmniVinci & \scoreci{0.405}{0.384}{0.426} & \scoreci{0.033}{0.022}{0.044} & \scoreci{0.116}{0.092}{0.143} & \scoreci{0.042}{0.022}{0.064} & \scoreci{0.076}{0.062}{0.091} & \scoreci{0.263}{0.247}{0.281} \\
\bottomrule
\end{tabular}
\caption{All 12 caption configurations: micro-F$_1$ and pointwise 95\% source-video bootstrap intervals.}
\label{tab:fullci_caption}
\end{table*}

\section{Audio-Path Verification and Audio Removal}
\label{app:audio}

Audio-path checks preceded full evaluation. We inspected multimodal token counts as audio duration changed, compared paired outputs with and without audio, and checked recognizable speech phrases and distinctive sounds against the media. These checks caught truncation to 30\,s in one preprocessor and dropped audio in one serving path; the affected paths were repaired before benchmarking. Cross-model agreement alone is not proof of correct perception.

\paragraph{Paired audio-removal comparison.}
We evaluated all nine open configurations and Gemini-3.1-Pro with audio removed from the same 1{,}024 clips, using the same prompt. Open-model runs disabled the audio input path; Gemini used audio-stripped video through the same API. For any score $S$, the comparison $\Delta_S=S(\mathrm{AV})-S(\mathrm{V})$ measures the performance gain from audio under these protocols. Audio removal also changes the input distribution, and visual evidence can predict plausible sounds; $\Delta_S$ is therefore not a causal decomposition of hearing, reasoning, and reporting.

\begin{table*}[t]
\centering\small
\setlength{\tabcolsep}{6pt}
\begin{tabular}{lcccccc}
\toprule
& \multicolumn{2}{c}{ALL} & \multicolumn{2}{c}{\aa} & \multicolumn{2}{c}{Audio-class recall} \\
\cmidrule(lr){2-3}\cmidrule(lr){4-5}\cmidrule(lr){6-7}
Model & AV & No audio & AV & No audio & AV & No audio \\
\midrule
Gemini-3.1-Pro & 0.692 & 0.626 & 0.762 & 0.459 & 0.794 & 0.586 \\
\midrule
Qwen3-O (think) & 0.608 & 0.546 & 0.172 & 0.121 & 0.664 & 0.461 \\
Nemotron (think) & 0.550 & 0.523 & 0.141 & 0.106 & 0.563 & 0.482 \\
Qwen3-O (inst.) & 0.491 & 0.415 & 0.012 & 0.000 & 0.579 & 0.308 \\
Qwen2.5-Omni & 0.418 & 0.409 & 0.201 & 0.117 & 0.540 & 0.440 \\
Nemotron (inst.) & 0.396 & 0.335 & 0.104 & 0.060 & 0.562 & 0.497 \\
InteractiveOmni & 0.280 & 0.259 & 0.062 & 0.087 & 0.395 & 0.323 \\
MiniCPM-o-4.5 & 0.265 & 0.180 & 0.024 & 0.017 & 0.418 & 0.228 \\
v-SALMONN~2+ & 0.254 & 0.153 & 0.126 & 0.000 & 0.400 & 0.106 \\
OmniVinci & 0.250 & 0.262 & 0.008 & 0.017 & 0.299 & 0.288 \\
\bottomrule
\end{tabular}
\caption{Paired audio-removal results for all ten evaluated configurations on the same 1{,}024 clips, using the fixed benchmark prompt. ALL and \aa\ are micro-F$_1$; the final columns report gold audio-class recall. Differences measure the performance gain from audio under the recorded input protocols, not a causal decomposition into hearing and inference.}
\label{tab:noaudio}
\end{table*}

\paragraph{Dialogue and reaction structure.}
The 453 gold \aa\ edges comprise 389 \texttt{in\_dialogue\_with} and 64 \texttt{responds\_to} relations. Table~\ref{tab:a2atype} reports the two relation types separately. Gemini-3.1-Pro's dialogue F$_1$ decreases by $0.331$ (95\% source-video bootstrap CI $[0.279,0.387]$) without audio. This supports a performance gain from audio on the dominant relation, while the lower reaction score makes the imbalance visible. The graph stores clip-level relations, not temporal boundaries or instance-grounded speaker identities.

\begin{table*}[t]
\centering\small
\setlength{\tabcolsep}{14pt}
\begin{tabular}{lcc}
\toprule
Model (raw) & Dialogue (389 gold edges) & Reaction (64 gold edges) \\
& F$_1$ [95\% CI] & F$_1$ [95\% CI] \\
\midrule
Gemini-2.5-Pro & $0.740\ [0.695,0.781]$ & $0.277\ [0.154,0.397]$ \\
Gemini-3.1-Pro & $0.813\ [0.777,0.846]$ & $0.396\ [0.252,0.525]$ \\
Gemini-3.5-Flash & $0.757\ [0.710,0.800]$ & $0.262\ [0.119,0.404]$ \\
Qwen3-Omni (think) & $0.200\ [0.148,0.256]$ & $0.000\ [0.000,0.000]$ \\
Qwen3-Omni (instruct) & $0.010\ [0.000,0.027]$ & $0.019\ [0.000,0.067]$ \\
Nemotron-3 (think) & $0.164\ [0.113,0.217]$ & $0.000\ [0.000,0.000]$ \\
Nemotron-3 (instruct) & $0.137\ [0.095,0.182]$ & $0.000\ [0.000,0.000]$ \\
Qwen2.5-Omni & $0.246\ [0.202,0.289]$ & $0.025\ [0.000,0.076]$ \\
MiniCPM-o-4.5 & $0.027\ [0.009,0.050]$ & $0.000\ [0.000,0.000]$ \\
InteractiveOmni & $0.089\ [0.051,0.130]$ & $0.000\ [0.000,0.000]$ \\
video-SALMONN~2+ & $0.171\ [0.132,0.210]$ & $0.000\ [0.000,0.000]$ \\
OmniVinci & $0.010\ [0.000,0.025]$ & $0.000\ [0.000,0.000]$ \\
\bottomrule
\end{tabular}
\caption{All twelve raw configurations by \aa\ relation type: \texttt{in\_dialogue\_with} (dialogue) and \texttt{responds\_to} (reaction). Pointwise 95\% intervals use 10{,}000 source-video bootstrap samples under the same full-graph alignment. A zero-TP configuration can yield a degenerate $[0,0]$ empirical bootstrap interval; this is not proof that its population score is zero.}
\label{tab:a2atype}
\end{table*}

\begin{figure*}[t]
\centering
\includegraphics[width=\textwidth]{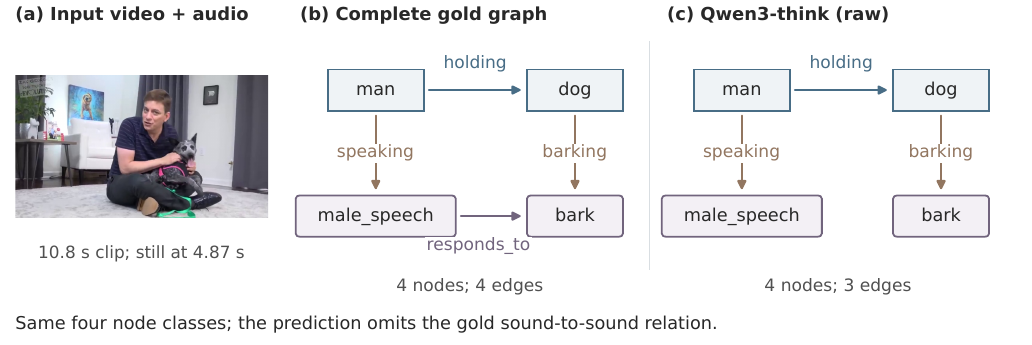}
\caption{Correct node classes do not guarantee recovery of the reference relations. For one dog-training clip, the archived Qwen3-Omni (think) raw prediction includes the same four node classes as gold but misses the audio--audio \texttt{responds\_to} edge. Both graphs are shown in full; free-text attributes are omitted, as they are not scored. The still provides visual context for a prediction made from the full video and audio. This is an illustrative selected case, not a population error-rate estimate.}
\label{fig:qualitative_prediction}
\end{figure*}

\paragraph{A relation error with a correct node inventory.}
Figure~\ref{fig:qualitative_prediction} compares an archived Qwen3-Omni (think) raw prediction with the complete gold graph for the dog-training clip also shown in the main paper. The prediction recovers all four node classes and all three visual--visual or visual--audio edges, but omits the gold \texttt{responds\_to} edge from \texttt{male\_speech} to \texttt{bark}. On this clip, node F$_1$ is $1.000$, edge F$_1$ is $0.857$, \aa\ F$_1$ is $0.000$, and ALL is $0.933$. This selected case illustrates why the evaluation reports relation families alongside node accuracy; it is not an estimate of the frequency of this error.

\paragraph{Length breakdown.}
Table~\ref{tab:length} gives the full duration breakdown for the standard video+audio setting: \aa\ micro-recall in the three duration ranges, with node recall on the longest range as a control.

\begin{table}[t]
\centering
\small
\setlength{\tabcolsep}{4.2pt}
\begin{tabular}{lccc|c}
\toprule
& \multicolumn{3}{c|}{\aa\ recall by duration} & node rec. \\
Model & $<$15\,s & 15--60\,s & $\geq$60\,s & $\geq$60\,s \\
\midrule
Gemini-2.5-Pro & 0.566 & 0.737 & 0.390 & 0.776 \\
Gemini-3.1-Pro & 0.688 & 0.766 & 0.542 & 0.786 \\
Gemini-3.5-Flash & 0.619 & 0.610 & 0.390 & 0.755 \\
\midrule
Qwen3-O (think) & 0.090 & 0.107 & 0.085 & 0.712 \\
Qwen3-O (inst.) & 0.011 & 0.005 & 0.000 & 0.624 \\
Nemotron (think) & 0.095 & 0.073 & 0.051 & 0.614 \\
Nemotron (inst.) & 0.095 & 0.063 & 0.085 & 0.619 \\
Qwen2.5-Omni & 0.238 & 0.249 & 0.169 & 0.565 \\
MiniCPM-o-4.5 & 0.016 & 0.015 & 0.000 & 0.316 \\
InteractiveOmni & 0.058 & 0.049 & 0.034 & 0.354 \\
v-SALMONN~2+ & 0.185 & 0.093 & 0.000 & 0.402 \\
OmniVinci & 0.000 & 0.010 & 0.000 & 0.229 \\
\bottomrule
\end{tabular}
\caption{Length breakdown (raw setting): \aa\ micro-recall by clip duration ($n = 536/382/106$ clips carrying $189/205/59$ gold \aa\ edges), with node recall on the ${\geq}60$\,s range as a control. These descriptive duration strata are not matched for clip content or relation composition.}
\label{tab:length}
\end{table}

% ─────────────────────────────────────────────────────────────
\section{Fine-Tuning Details}
\label{app:ft}

This appendix details the fine-tuning experiment summarized in \S\ref{sec:ft}. The canonical split is grouped by \emph{source video} so no video contributes clips to both sides (seed 42): 364 videos / 827 clips for training and 91 videos / 197 clips for testing. We fine-tune two open instruct configurations spanning the open size range, Qwen2.5-Omni-7B and Qwen3-Omni-30B (instruct), with LoRA (rank 16, $\alpha{=}32$, dropout 0.05) on the language model only, vision and audio encoders and aligners frozen, for 2 epochs at learning rate $10^{-4}$ (effective batch 8). Training pairs are the byte-identical benchmark prompt (raw setting) with the gold graph JSON as target, and each model is trained under the same audio input path and caps as its benchmark runs, so training and evaluation match. Evaluation reuses the benchmark runners verbatim (same serving stack, official decoding). The runs are deliberately cheap (55 minutes on one H100 for the 7B, 5.5 hours on one H200 for the 30B) and we performed no hyperparameter search.

\begin{table*}[t]
\centering
\small
\setlength{\tabcolsep}{6pt}
\begin{tabular}{lccccccc}
\toprule
Configuration & node & \vv & \va & \aa & edge & ALL & audio rec. \\
\midrule
Qwen2.5-Omni-7B & 0.568 & 0.125 & 0.337 & 0.222 & 0.226 & 0.406 & 0.537 \\
\quad $-$A & 0.542 & 0.107 & 0.365 & 0.119 & 0.221 & 0.394 & 0.456 \\
\quad tuned & 0.744 & 0.418 & \best{0.605} & \best{0.597} & 0.517 & 0.638 & 0.741 \\
\quad tuned, $-$A & 0.679 & 0.431 & 0.526 & 0.497 & 0.477 & 0.585 & 0.533 \\
\midrule
Qwen3-O-30B (inst.) & 0.598 & 0.174 & 0.367 & 0.000 & 0.260 & 0.447 & 0.578 \\
\quad $-$A & 0.517 & 0.196 & 0.256 & 0.000 & 0.212 & 0.380 & 0.364 \\
\quad tuned & \best{0.747} & \best{0.464} & 0.579 & 0.539 & \best{0.523} & \best{0.644} & \best{0.745} \\
\quad tuned, $-$A & 0.686 & 0.457 & 0.519 & 0.486 & 0.486 & 0.595 & 0.497 \\
\midrule
Qwen3-O-30B (think) & 0.709 & 0.342 & 0.592 & 0.140 & 0.445 & 0.591 & 0.657 \\
Gemini-3.1-Pro & 0.772 & 0.471 & 0.632 & 0.715 & 0.557 & 0.672 & 0.797 \\
\quad $-$A & 0.730 & 0.492 & 0.579 & 0.504 & 0.528 & 0.636 & 0.625 \\
\bottomrule
\end{tabular}
\caption{LoRA fine-tuning on the \avsg training split, evaluated on the 197 held-out test clips (raw setting; \muf per family, audio rec.\ = gold audio-class recall). Untuned rows are the main-benchmark runs (Table~\ref{tab:main}) restricted to these clips, hence small differences from full-set numbers; $-$A rows are the no-audio test of Appendix~\ref{app:audio} restricted the same way. Bold marks the best open-model with-audio value per column. Both tuned models surpass the strongest untuned open configuration (Qwen3-Omni think) and approach Gemini-3.1-Pro.}
\label{tab:ft}
\end{table*}

\paragraph{Results.}
On the same 197 test clips, ALL increases from $0.406$ to $0.638$ for Qwen2.5-Omni and from $0.447$ to $0.644$ for Qwen3-Omni-instruct. Both tuned configurations exceed the strongest untuned open configuration on this split (Qwen3-think, $0.591$), while Gemini-3.1-Pro reaches $0.672$. Improvements occur across all families, including Qwen3-instruct \aa\ from $0.000$ to $0.539$. The training targets supervise both graph content and annotation conventions, so these gains do not identify which internal capability changed.

\paragraph{Change in the performance gain from audio.}
We compare the paired AV-minus-no-audio gap before and after tuning on the same test clips. For Qwen2.5-Omni, the change in audio-class recall gap is $+0.126$ with 95\% CI $[0.065,0.188]$, while the \aa\ F$_1$ gap change is $-0.003$ with CI $[-0.127,0.128]$ (Table~\ref{tab:ftgap}). The former supports a larger performance gain from audio for sound-class prediction; the latter does not resolve a direction of change for \aa. It is not evidence that fine-tuning cannot improve hearing.

\begin{table}[t]
\centering\small
\begin{tabular}{lrr}
\toprule
Qwen2.5-Omni metric & Gap change & 95\% CI \\
\midrule
Audio-class recall & $+0.126$ & $[0.065,0.188]$ \\
\aa\ F$_1$ & $-0.003$ & $[-0.127,0.128]$ \\
\bottomrule
\end{tabular}
\caption{Change in the paired audio-removal gap after LoRA, on 197 clips from 91 held-out source videos. Intervals use 10{,}000 paired source-video bootstrap draws.}
\label{tab:ftgap}
\end{table}

\paragraph{Scope.}
These are single training runs with no hyperparameter search. Frozen audiovisual encoders do not imply that the trainable language model cannot change its use of audio features. We release source-grouped split indices so subsequent work can compare both graph-generation scores and the performance gain from audio under the same protocol.

\section{Inference and Reproducibility}
\label{app:repro}

% ─────────────────────────────────────────────────────────────
\subsection{Inference settings}

Open models ran from official checkpoints, each on a single GPU: full benchmark runs on one NVIDIA H100 NVL (94\,GB), with decode-only heal passes additionally executed on NVIDIA A100-SXM4 (80\,GB) nodes.

\paragraph{Model-specific inference settings.}
Table~\ref{tab:inferenceprotocol} records the campaign's launch settings, checked against the dated June--July worklogs, launch scripts, and runners. All 2{,}048 saved Gemini raw/caption requests set only the JSON response MIME type: they do not override temperature, top-$p$, or output-token limits. Open-model settings below distinguish total output-token caps from reasoning budgets. For open models, parameters not explicitly overridden remain governed by the saved checkpoint configuration; API-side media processing is not assumed identical to local preprocessing.

\paragraph{Recovery settings are separate.}
For example, the Nemotron-thinking recovery pass added presence penalties of 1.5 then 2.0 and allowed up to $16{,}384+4{,}096$ output tokens so an answer could follow the reasoning budget. These are recovery overrides on failed records, distinct from the main-pass settings in Table~\ref{tab:inferenceprotocol}. OmniVinci also retries cap-hitting outputs with repetition penalty 1.3; the InteractiveOmni and SALMONN runners use cap-hit retries with penalty 1.1. Qwen uses a presence-penalty retry. The task prompt remains fixed.

\paragraph{Frame and API protocols.}
Open models used their supported preprocessing and inference recipes; Gemini used the Vertex batch API with JSON response mode and no vocabulary enums. These input and API paths are not identical. Doubling the Qwen3-Omni-think frame cap from 16 to 32 on the same 1{,}024 clips changes ALL by $-0.00028$ (paired 95\% CI $[-0.01067,0.01005]$). This control shows no resolved improvement for that cap change, not equivalence of all frame samplers or API protocols. Three decoding seeds yielded ALL $0.608/0.603/0.613$ ($\sigma=0.005$); seed variability is separate from source-video bootstrap uncertainty. Serving stacks varied with model support (vLLM or reference implementations). Thinking configurations used their official reasoning budgets, including 16{,}384 tokens where applicable.

\paragraph{Scoring contract and prediction versions.}
The scorer accepts gold \texttt{ground\_truth\_nodes/edges} and prediction \texttt{nodes/edges} records, uses class/modality-preserving node alignment, and ignores attributes. Modality is inferred from the ID prefix: IDs beginning with \texttt{v} are visual and other prefixes are treated as audio by the archived scorer. It preserves out-of-vocabulary labels, but drops edges with nonexistent endpoints. The standalone CLI matches records by filename; evaluation must first verify complete coverage rather than silently compare only the intersection. All reported configurations cover the expected 1{,}024 clips (or the fixed 197-clip test subset), with unrecoverable predictions scored as empty graphs. The CI analysis uses the prediction versions matching the main-table point estimates, including the original Nemotron instruct files, and records hashes and schema checks in its manifest.

\noindent\begin{minipage}{\linewidth}
From the root of the \href{\AVSGRepositoryURL}{public repository}, the cohort-aware scorer reproduces Gemini-3.1-Pro raw ALL $=0.692$ on all 1{,}024 clips:
{\small
\begin{verbatim}
pred=results/predictions/main
pred=$pred/gemini-3.1-pro_raw.jsonl
python -m evaluation.score \
  --predictions "$pred" --split full
\end{verbatim}
}
\end{minipage}\par
\noindent This checks the evaluation entry point; model inference additionally requires the documented checkpoints, media access, and model-specific dependencies. The repository includes the source-grouped split definition (\texttt{data/splits/split\_v1.json}) and test-clip list.

\subsection{Output validity and recovery}
\label{app:heal}

\paragraph{Observed generation failures.}
Invalid outputs included unfinished JSON and repetition loops, often in free-text attributes, with recorded rates ranging from 1/2{,}048 outputs for Qwen3-think to approximately 6\% for MiniCPM-o before recovery. Thinking configurations could also exhaust their reasoning budget without emitting a graph. Parse validity is distinct from semantic correctness or complete schema compliance.

\paragraph{Decode-only healing.}
Invalid records are re-sampled with the model's own runner under escalating decode-side changes only (fresh seeds, temperature, repetition/presence penalties, extra answer tokens above the reasoning budget); the prompt is never modified, per-model or per-clip. Penalties trade off against JSON structure (which legitimately repeats tokens): mild values (repetition penalty $1.10$--$1.30$, presence penalty $1.5$) heal; aggressive values ($\geq 1.45$) produce fast, complete, unparseable output. \texttt{no\_repeat\_ngram} bans are unusable for JSON.

\paragraph{Parser repair, audited.}
The shared parser recovers structure with a ladder of repairs, least destructive first (fence stripping; first-object decode with multi-object merging (one model returns its visual and audio graphs as two concatenated JSON objects); bracket-balancing; bare-key quoting; longest-salvageable-prefix recovery, accepted only if it contains nodes). Every ladder stage was adopted only after re-parsing \emph{all} models' raw outputs old-vs-new with zero changes to previously-parseable records. Recovered outputs are part of the evaluated inference protocol. Re-sampling can change graph content as well as syntax, so recovery is not treated as a purely formatting operation.

\begin{samepage}
\paragraph{What remains.}
After healing, 8 of 24{,}576 records (0.03\%; all MiniCPM-o, all on clips of 5--9\,minutes) remained unparseable across $15+$ independent attempts spanning temperatures, penalties, and parser generations, persistent repetition failures under the tested recovery settings. They are scored as empty graphs.

% ─────────────────────────────────────────────────────────────
\end{samepage}
\newpage
\subsection{Prompt-Format Diagnostic}
\label{app:promptdiag}

A 100-clip OmniVinci diagnostic replaced placeholder templates with a filled JSON example and added an explicit 4--6-node instruction. ALL rose from $0.251$ to $0.315$, two-node outputs fell from 68\% to 25\%, and node recall increased by $0.109$ with approximately unchanged precision. This shows prompt-format sensitivity for that configuration and sample. It does not bound the benefit of prompt optimization for other models or establish that remaining differences are purely perceptual. Main-table results retain the shared fixed prompt with three worked examples.

\clearpage
\onecolumn
\begin{table}[!ht]
\centering\footnotesize
\setlength{\tabcolsep}{4pt}
\begin{tabular}{p{0.18\textwidth}p{0.15\textwidth}p{0.34\textwidth}p{0.25\textwidth}}
\toprule
Configuration & Backend & Media preprocessing & Main-pass decoding \\
\midrule
Gemini-2.5-Pro, 3.1-Pro, 3.5-Flash & Vertex batch API & MP4 with video and audio; API-side frame sampling & JSON MIME type; no explicit sampling or output-token overrides \\
Qwen3-Omni, think & vLLM 0.9.3, V0 & 2 fps; cap 16 frames; 200{,}704 pixels/frame; interleaved in-video audio & $T=0.6$, top-$p=0.95$, top-$k=20$; output cap 16{,}384 \\
Qwen3-Omni, instruct & Same stack & Same preprocessing & Same sampling; output cap 8{,}192 \\
Qwen2.5-Omni & Same stack & 2 fps; cap 16 frames; full audio supplied separately & $T=0.6$, top-$p=0.95$, top-$k=20$; output cap 4{,}096 \\
Nemotron-3, instruct & vLLM 0.20 server & MP4 extraction; 2 fps, cap 32 frames; in-video audio & $T=0.2$, top-$p=1$, top-$k=1$; output cap 3{,}072 \\
Nemotron-3, think & Same server & Same preprocessing & $T=0.6$, top-$p=0.95$, no top-$k$ override; reasoning 16{,}384, total cap 18{,}432 \\
MiniCPM-o-4.5 & Transformers reference code & 1 fps / 1 s audio interleave; 16 kHz mono; one slice/frame; input cap 32{,}768 tokens & Sampling, $T=0.7$; output cap 4{,}096 \\
OmniVinci & Transformers reference code & 32 frames; audio enabled with \texttt{audio\_chunk\_length=max\_3600} & Greedy; repetition penalty 1.10; output cap 1{,}024 \\
InteractiveOmni & Transformers reference code & 32 frames, one tile/frame; full 16 kHz mono audio in windows of at most 30 s & Sampling; no explicit temperature override; output cap 4{,}096 \\
video-SALMONN~2+ & Transformers reference code & 16--768 frames; interval parameter 0.1; pixel cap 61{,}250; 30 s Whisper audio windows & Greedy; output cap 4{,}096 \\
\bottomrule
\end{tabular}
\caption{Campaign inference settings for all twelve configurations; caps are token counts unless otherwise stated. Qwen's V0 engine is required for the recorded in-video path. Decode-only recovery uses separate overrides (Appendix~\ref{app:heal}).}
\label{tab:inferenceprotocol}
\end{table}

\subsection{The Benchmark Prompt}
\label{app:prompt}

The complete system prompt, byte-identical for every model and
both settings (${\sim}2.3$k tokens), is followed by the two user
turns. In the \textbf{raw} setting, the model receives only the
clip's video and audio. In the appendix-only \textbf{caption}
setting, the same clip is used and its LongVALE source caption is
appended as a hint; the caption was not written for \avsg. Only
role packaging and each model's official sampling configuration
vary across models. Lines are re-wrapped for print. The canonical prompt is in \href{\AVSGRepositoryURL/blob/main/evaluation/prompt.py}{\texttt{evaluation/prompt.py}}.

% Side rules off: breakable boxes drop their left/right edges at page breaks,
% so this appendix uses top/bottom rules only (open sides, like a ruled block).
\begin{refbox}[breakable, left=6pt, right=6pt, leftrule=0pt, rightrule=0pt,
  sharp corners]{System prompt --- byte-identical for every model and both settings}
\small
\begin{verbatim}
You are an expert at Audio-Visual Scene Graph annotation.

TASK
Given a short video clip (with audio), produce a scene graph capturing the MAIN
IDEA of the clip: what you SEE (visual nodes), what you HEAR (audio nodes), and
the relationships (edges) between them. All edges are HUMAN-CENTERED: they flow
from a human/group node out to objects and sounds (exception: autonomous objects
like a ringing phone or a revving engine are their own source).

OUTPUT
Return ONLY one JSON object, no prose and no markdown fences:
{"nodes": [{"id": "v1", "class": "<visual class>", "attribute": "<short phrase>"},
           {"id": "a1", "class": "<audio class>", "attribute": "<short phrase>"}],
 "edges": [{"source": "<id>", "edge": "<edge>", "target": "<id>"}]}
Visual ids are v1,v2,...; audio ids are a1,a2,.... Use ONLY the classes and edges
listed below; never invent new ones. Give every node a short "attribute" (free
text, not scored).

NODE COUNT
2-10 nodes total (visual+audio); target 4-6 (about 2-3 visual + 2-3 audio).
Annotate important things first; do not pad to a count; never exceed 10.

VISUAL NODES
DO annotate: people, animals, instruments being played, objects being interacted
with, spatial anchors (car, court). Include people who are part of the event even
if silent. DON'T annotate: static/uninvolved objects, background clutter, random
passersby. Put clothing/footwear/hats/jewelry in the person's attribute, not as nodes.
Visual classes (use exactly):
  People: man, woman, boy, girl, baby, crowd, band, team
  Animals: dog, cat, horse, bird, cow
  Objects: phone, camera, microphone, guitar, ball, board, book, cup, bottle, bowl,
  food, bag, box, paper, drum, gun, rod, rope, bat, toy, plate, spoon, knife, brush,
  flag, piano, card, can, scissors, dumbbell, shoe, flute, pen, trumpet, violin, fish,
  sword, axe, pan, hammer, accordion
  Vehicles: car, motorcycle, bicycle, boat, bus
  Furniture: chair, bed, desk, door, window
  Scene: screen, sign, water, grass, tree, field, court, fire, building
  Body: hand
Group nodes (do not split into individuals): crowd = >=3 people doing the same thing;
band = musicians performing together incl. the singer; team = players competing.
If everyone does the same thing -> group node; if someone has a distinct role ->
give that person an individual node.
Special rules:
  - Age/gender by appearance: baby (0-2), boy/girl (2-12), man/woman (13+); use
    baby only when gender is not identifiable.
  - hand: only when the person is NOT visible; otherwise the person is the source.
  - microphone: only when held by someone (skip a mic on a stand).
  - Instruments: one node per instrument type; sub-type goes in attribute.
Common substitutions (output the listed class, put the real item in attribute):
  banjo/ukulele/bass guitar -> guitar; cello/double bass/viola -> violin;
  saxophone -> trumpet; electronic keyboard -> piano; basketball/soccer ball -> ball;
  funnel -> cup; wheelchair -> chair; power cord/cable/leash -> rope;
  lake/river/pond -> water; wok/frying pan/skillet -> pan; bucket/pot/kettle -> bowl;
  microwave/fridge -> box; truck -> car; skateboard/surfboard/sled/snowboard/ski ->
  board;
  hiking pole/walking stick/shovel/umbrella -> rod; gavel/mallet/sledgehammer ->
  hammer;
  golf club/hockey stick/cricket bat -> bat; balloon/sculpture/toy figure -> toy;
  TV/laptop/monitor -> screen; train/subway -> bus; drone/ATV -> motorcycle;
  cash bills -> paper; vinyl record/DVD -> card; cigarette/vape/pipe -> bottle.
For anything not in the vocab or this table, substitute the closest listed class or
skip it if it is not central.

AUDIO NODES
Create nodes for the obvious sounds that capture the main idea.
Audio classes (use exactly):
  Voice: male_speech, female_speech, laughter, crying, male_singing, female_singing,
  child_singing, panting, coughing
  Music (instrument visible): guitar_sound, piano_sound, drum_sound, violin_sound,
  trumpet_sound, flute_sound, accordion_sound
  Background (always isolated): background_music, background_sound, sound_effect
  Crowd: crowd_sound, applause
  Animal: bark, meow, chirp
  Mechanical: engine, footstep, phone_ring, whistle, gunshot, splash, door_sound,
  crashing_sound
  Environment: wind, rain
  Contact: crinkling, scraping
Key rules:
  - male_speech/female_speech = ALL linguistic speech (calm, shouting, whispering);
    tone goes in attribute. man/boy -> male_*, woman/girl -> female_*, baby -> crying
    or laughter (child_singing for cooing).
  - Visible instrument -> [instrument]_sound, with a "playing" V2A edge FROM THE
    HUMAN (never from the instrument). Instrument never visible -> background_music.
  - background_music, background_sound, sound_effect are ALWAYS isolated (no edges).
  - crowd_sound = all crowd vocalizations (cheering, chanting, singing along,
    murmuring); use applause only for distinct clapping-as-reaction.
  - One speech node per distinguishable speaker; shared sounds (laughter,
    guitar_sound) = one node.
  - Orphan audio nodes are fine: a sound with no visible source (off-screen voice,
    hidden music, ambient) is a node with no edge. A clip may have audio nodes and
    zero V2A edges.

EDGES
Most specific edge wins; action edges beat spatial edges; do not stack redundant
edges. Store symmetric edges once with the LOWER id as source.
V2V (visual -> visual):
  Action: eating, drinking_from, filming (camera visible in hand), aiming_at,
    fishing, riding (horse/motorcycle/bicycle; cars use inside), swimming_in,
    hitting (non-musical impact), kicking, throwing, playing_with [sym, mutual play],
    playing (person -> instrument), pointing_at, wearing, holding (grip; subsumes
    touching), sitting_on, standing_on, lying_on, watching (person -> screen/
    performer/animal; never person<->person in conversation), walking_toward,
    walking_through, touching (last resort).
  Spatial: inside (all people in cars), on, above, surrounded_by (encloser is
    physically all around), in_front_of (source closer to camera), next_to [sym].
  in_front_of: human -> object, human is source; band/performer -> crowd at a
    concert (this replaces "crowd watching band"); people facing each other -> use
    next_to, never in_front_of.
  NEVER use: behind, under, beneath, below, looking_at, vocalizing, striking,
    strumming, surrounding, shouting, shooting, dancing.
V2A (visual -> audio, from the HUMAN): singing, speaking, crying, laughing, panting,
  coughing, playing (all instruments), hitting, cheering, scraping, crinkling,
  kicking, clapping, barking, meowing, chirping, splashing, pouring, revving,
  slamming, clicking, stepping (-> footstep), ringing (phone -> phone_ring; phone
  is the source).
A2A (audio <-> audio): in_dialogue_with [sym, back-and-forth conversation],
  responds_to (one-way, non-conversational, e.g. a crowd reacting to a speaker).
  No edge if sounds merely co-occur; background audio is always isolated.
Shared edges: playing, hitting, kicking, singing, crying, coughing, panting,
  laughing work as BOTH V2V and V2A - visual target makes it V2V, audio target V2A.


\end{verbatim}
\end{refbox}

\clearpage
\begin{refbox}[left=6pt, right=6pt, leftrule=0pt, rightrule=0pt,
  sharp corners]{System prompt (continued) --- worked examples}
\small
\begin{verbatim}
EXAMPLES
# Concert (band in_front_of crowd; crowd_sound isolated)
{"nodes": [
  {"id": "v1", "class": "band", "attribute": "rock band on stage"},
  {"id": "v2", "class": "crowd", "attribute": "audience"},
  {"id": "v3", "class": "guitar", "attribute": "electric guitar"},
  {"id": "v4", "class": "drum", "attribute": "drum kit"},
  {"id": "a1", "class": "guitar_sound", "attribute": "guitar riff"},
  {"id": "a2", "class": "drum_sound", "attribute": "drum beat"},
  {"id": "a3", "class": "male_singing", "attribute": "lead vocalist"},
  {"id": "a4", "class": "crowd_sound", "attribute": "crowd cheering"}],
 "edges": [
  {"source": "v1", "edge": "in_front_of", "target": "v2"},
  {"source": "v1", "edge": "playing", "target": "v3"},
  {"source": "v1", "edge": "playing", "target": "v4"},
  {"source": "v1", "edge": "playing", "target": "a1"},
  {"source": "v1", "edge": "playing", "target": "a2"},
  {"source": "v1", "edge": "singing", "target": "a3"}]}
# Conversation (inside, next_to, speaking, in_dialogue_with)
{"nodes": [
  {"id": "v1", "class": "man", "attribute": "driver"},
  {"id": "v2", "class": "woman", "attribute": "passenger"},
  {"id": "v3", "class": "car", "attribute": "car interior"},
  {"id": "a1", "class": "male_speech", "attribute": "man talking"},
  {"id": "a2", "class": "female_speech", "attribute": "woman talking"}],
 "edges": [
  {"source": "v1", "edge": "inside", "target": "v3"},
  {"source": "v2", "edge": "inside", "target": "v3"},
  {"source": "v1", "edge": "next_to", "target": "v2"},
  {"source": "v1", "edge": "speaking", "target": "a1"},
  {"source": "v2", "edge": "speaking", "target": "a2"},
  {"source": "a1", "edge": "in_dialogue_with", "target": "a2"}]}
# Unboxing (hand since person not visible; off-screen narrator isolated)
{"nodes": [
  {"id": "v1", "class": "hand", "attribute": "hands opening box"},
  {"id": "v2", "class": "box", "attribute": "cardboard box"},
  {"id": "a1", "class": "crinkling", "attribute": "cardboard tearing"},
  {"id": "a2", "class": "male_speech", "attribute": "man narrating off-screen"}],
 "edges": [
  {"source": "v1", "edge": "holding", "target": "v2"},
  {"source": "v1", "edge": "crinkling", "target": "a1"}]}
\end{verbatim}
\end{refbox}

\begin{refbox}[left=6pt, right=6pt, leftrule=0pt, rightrule=0pt,
  sharp corners]{User turn --- video+audio (raw) setting}
\small
\begin{verbatim}
Analyze this clip and output its audio-visual scene graph as the JSON object.
\end{verbatim}
\end{refbox}

\begin{refbox}[left=6pt, right=6pt, leftrule=0pt, rightrule=0pt,
  sharp corners]{User turn --- video+audio+caption setting}
\small
\begin{verbatim}
Analyze this clip and output its audio-visual scene graph as the JSON object.

Reference caption (a hint only; the video and audio are the ground truth): 
  "<the source caption>"
\end{verbatim}
\end{refbox}

\end{document}